\documentclass{article}

\usepackage[T1]{fontenc}
\usepackage{microtype}
\usepackage{graphicx}
\graphicspath{{media/}}
\usepackage{subcaption}
\usepackage{booktabs} %

\usepackage{hyperref}

\usepackage[preprint]{icml2026}

\usepackage{amsmath}
\usepackage{amssymb}
\usepackage{mathtools}
\usepackage{amsthm}

\usepackage[capitalize,noabbrev]{cleveref}

\theoremstyle{plain}
\newtheorem{theorem}{Theorem}[section]
\newtheorem{proposition}[theorem]{Proposition}

\theoremstyle{definition}

\theoremstyle{remark}

\usepackage[textsize=tiny]{todonotes}

\input{commands}
\input{competency}

\usepackage{tikz}
\usetikzlibrary{arrows.meta,patterns,decorations.pathreplacing,calc}
\usepackage{pgfplots}
\usepackage{adjustbox}
\pgfplotsset{compat=1.18}
\definecolor{opfill}{HTML}{FDF3D3}
\definecolor{opdraw}{HTML}{D4A84B}
\definecolor{infill}{HTML}{DCEAF8}
\definecolor{indraw}{HTML}{5B8FC9}
\definecolor{learnfill}{HTML}{DDEFD8}
\definecolor{learndraw}{HTML}{6AA35E}
\definecolor{outfill}{HTML}{ECE3F6}
\definecolor{outdraw}{HTML}{8D6CB9}
\definecolor{zoomdraw}{HTML}{4F81BD}
\definecolor{condcolor}{HTML}{3F8F4E}
\definecolor{selfcolor}{HTML}{C0504D}
\definecolor{selffill}{HTML}{F8DCDA}
\definecolor{inkgray}{HTML}{555555}

\definecolor{chunkone}{HTML}{68439E}
\definecolor{chunktwo}{HTML}{087565}
\definecolor{chunkthree}{HTML}{285BA4}
\tikzset{
  protocol frame/.style={circle, draw=black, fill=black, inner sep=0pt, minimum size=1.5mm},
  missing frame/.style={protocol frame, fill=white, draw=inkgray, dash pattern=on 1.2pt off 1pt},
  protocol input/.style={sq, minimum size=3.3mm, fill=#1!12, draw=#1, text=#1},
  buffered/.style={draw=#1, densely dashed, line width=0.9pt},
}

\tikzset{
  mfig/.style={
    execute at begin picture={%
      \renewcommand{\scriptsize}{\fontsize{7}{8}\selectfont}%
      \renewcommand{\tiny}{\fontsize{5.5}{6.5}\selectfont}},
    font=\sffamily\scriptsize,
    color=black,
    line cap=round, line join=round,
    >={Stealth[length=1.6mm,width=1.2mm]},
    every node/.style={align=center, inner sep=1.5pt},
  },
  box/.style={rounded corners=1.8pt, draw, line width=0.5pt,
    minimum height=5.2mm, inner xsep=3pt, inner ysep=1.5pt},
  op/.style={box, fill=opfill, draw=opdraw},
  inp/.style={box, fill=infill, draw=indraw},
  learn/.style={box, fill=learnfill, draw=learndraw},
  outp/.style={box, fill=outfill, draw=outdraw},
  tensor/.style={box, fill=white, draw=inkgray},
  selfbox/.style={box, fill=selffill, draw=selfcolor},
  zoom/.style={draw=zoomdraw, dashed, line width=0.7pt, rounded corners=2pt,
    dash pattern=on 3pt off 2pt},
  zoomlink/.style={draw=zoomdraw, dashed, line width=0.6pt,
    dash pattern=on 3pt off 2pt},
  ztitle/.style={font=\sffamily\scriptsize\bfseries, anchor=south west,
    inner sep=1pt},
  flow/.style={->, line width=0.55pt, draw=black},
  cond/.style={->, line width=0.5pt, draw=condcolor, densely dashed},
  tok/.style={circle, draw, line width=0.45pt, fill=white,
    minimum size=2.6mm, inner sep=0pt},
  nulltok/.style={tok, pattern=north east lines, pattern color=inkgray},
  latenttok/.style={tok, fill=learnfill, draw=learndraw},
  statetok/.style={tok, fill=outfill, draw=outdraw},
  sumnode/.style={circle, draw, line width=0.5pt, fill=white,
    minimum size=3.4mm, inner sep=0pt, font=\sffamily\small},
  gatenode/.style={circle, draw=condcolor, line width=0.5pt, fill=white,
    minimum size=3.0mm, inner sep=0pt, font=\sffamily\tiny, text=condcolor},
  note/.style={font=\sffamily\tiny, text=inkgray},
  sq/.style={draw, line width=0.4pt, minimum size=3.0mm, inner sep=0pt},
}

\icmltitlerunning{RoPlay: Scaling Imitation Learning Creates Human-Like Agents}

\begin{document}

\twocolumn[
  \icmltitle{\modelname{}: Scaling Imitation Learning Creates Human-Like Agents \\
    in Multiplayer 3D Environments}

  \icmlsetsymbol{equal}{*}

  \begin{icmlauthorlist}
    \icmlauthor{David Durst}{equal,roblox}
    \icmlauthor{Yuguang Yue}{equal,roblox}
    \icmlauthor{Alex Ustimenko}{equal,roblox}
    \icmlauthor{Thomas Lane}{roblox}
    \icmlauthor{Bo Deng}{roblox}
    \icmlauthor{John Wu}{roblox}
    \icmlauthor{Daniel Zhang}{roblox}
    \icmlauthor{Anson Chen}{roblox}
    \icmlauthor{Dian Jia}{roblox}
    \icmlauthor{Kevin Logan}{roblox}
    \icmlauthor{Janet (Yu) Jin}{roblox}
    \icmlauthor{Yongzhen Qiu}{roblox}
    \icmlauthor{Patrick Liu}{roblox}
    \icmlauthor{Ziyu Guo}{roblox}
    \icmlauthor{Chris Green}{roblox}
    \icmlauthor{Samuel Hunt}{roblox}
    \icmlauthor{Karl Rehm}{roblox}
    \icmlauthor{Yunze Zeng}{roblox}
    \icmlauthor{Nameer Hirschkind}{roblox}
    \icmlauthor{AnPhu Dung}{roblox}
    \icmlauthor{David O'Sullivan}{roblox}
    \icmlauthor{Qi Wu}{roblox}
    \icmlauthor{Jack Boever}{roblox}
    \icmlauthor{Jesse Delan}{roblox}
    \icmlauthor{Xiao Yu}{roblox}
    \icmlauthor{Kyle Spence}{roblox}
    \icmlauthor{Wenzhe Shi}{equal,roblox}
  \end{icmlauthorlist}

  \icmlaffiliation{roblox}{Roblox, San Mateo, CA, USA}

  \icmlcorrespondingauthor{David Durst}{ddurst@roblox.com}

  \icmlkeywords{Imitation Learning, Game Agents, Behavior Cloning, ICML}

  \vskip 0.3in
]

\printAffiliationsAndNotice{\icmlEqualContribution}

\begin{abstract}
  The progress of artificial intelligence is commonly measured by the ability to match or surpass human performance. However, in multiplayer games, an agent must play competently and in a manner that resembles human play.
  Despite recent advances in generalist game-playing agents, their evaluation has focused almost exclusively on competency.
  In this paper, we investigate a question that remains open: how do competency and human likeness scale with training data?
  We present \modelname{}, a behavior model that observes the state of the game engine rather than pixels. We train it on 1M hours of human gameplay across 16 Roblox games, about $13.3\times$ as much data as the largest previous scaling study in games.
  Increasing the amount of training data from 16k to 1M hours raises the mean competency score across nine games from \compresult{$\compSixteen$} to \compresult{$\compMillion$}.
  Human likeness, the rate at which annotators pick the agent rather than a human player as the human, rises from 15\% with 16k hours of training data to 28\% with 250k hours.
  Our model outperforms previous state-of-the-art agents by a substantial margin on both measures.
  To our knowledge, this is the first study to quantify how human likeness scales with training data.
  To accommodate latency and frame drops in real-time play, we propose a novel inference protocol that pipelines prediction with gameplay and schedules each subaction by its timestamp.
  At 100\,ms end-to-end latency, our protocol preserves the baseline win rate within measurement noise.
  Without the protocol, the same model wins at most 12\% of its 1v1 matches in Rivals against a copy of itself running the protocol without added stress.
\end{abstract}
\section{Introduction}
\label{sec:introduction}

\begin{figure*}[t]
  \centering
  \definecolor{ourline}{HTML}{3B4CC0}
\definecolor{baseink}{HTML}{595959}
\tikzset{
  bgs/.style={mark=square*, color=baseink},
  bsp/.style={mark=triangle*, color=baseink, mark size=1.9pt},
  bop/.style={mark=diamond*, color=baseink, mark size=1.9pt},
  blu/.style={mark=pentagon*, color=baseink, mark size=1.7pt}
}
\pgfplotsset{
  scal/.style={
    scale only axis, height=2.8cm,
    log basis x=10,
    tick label style={font=\sffamily\tiny}, label style={font=\sffamily\scriptsize},
    title style={font=\sffamily\scriptsize\bfseries, yshift=-1.5ex},
    tick align=outside, axis line style={line width=0.4pt}, major tick length=2pt,
    every axis plot/.append style={line width=0.9pt},
    ymajorgrids, grid style={line width=0.2pt, draw=black!12},
    axis x line*=bottom, axis y line*=left,
    clip=false,
  },
  datax/.style={
    xmin=11000, xmax=1.4e6,
    xtick={15625,31250,62500,125000,250000,500000,1000000},
    xticklabels={16k,,62k,,250k,,1M},
    xlabel={Training hours (1.2B model)},
  },
  ours/.style={color=ourline, mark=*, mark size=1.4pt},
  fit/.style={color=ourline!55, densely dashed, line width=0.6pt, mark=none},
  base/.style={
    scale only axis, height=2.8cm, width=0.95cm,
    xmin=0.4, xmax=4.6, xtick=\empty, yticklabels={}, extra y tick labels={},
    axis x line*=bottom, axis y line*=left,
    tick align=outside, major tick length=2pt, axis line style={line width=0.4pt},
    ymajorgrids, grid style={line width=0.2pt, draw=black!12},
    title style={font=\sffamily\tiny, yshift=-1.5ex},
    only marks, mark size=1.5pt,
  },
  comp/.style={ymin=-2.2, ymax=1.5, ytick={-2,-1,0,1},
    yticklabels={$-2$,$-1$,$0$,$+1$}},
  like/.style={ymin=0, ymax=52, ytick={0,10,20,30,40},
    extra y ticks={50}, extra y tick labels={50},
    extra y tick style={grid=major,
      major grid style={draw=black!50, densely dotted, line width=0.6pt},
      tick label style={font=\sffamily\tiny}}},
}
\newcommand{\baselinepts}[4]{%
  \addplot[bgs] coordinates {(1,#1)};
  \addplot[bsp] coordinates {(2,#2)};
  \addplot[bop] coordinates {(3,#3)};
  \addplot[blu] coordinates {(4,#4)};
}
\begin{tikzpicture}[font=\sffamily]
  \begin{axis}[scal, xmode=log, datax, name=aL, width=4.3cm, title={Validation loss},
      ymin=0.835, ymax=0.955, ytick={0.84,0.86,0.88,0.90,0.92,0.94},
      yticklabel style={/pgf/number format/fixed, /pgf/number format/precision=2}]
    \addplot[fit, domain=13000:1.25e6, samples=40] {0.8142 + 3.866*x^(-0.3534)};
    \addplot[ours, only marks] coordinates {(15625,0.9408) (31250,0.9165) (62500,0.8897)
      (125000,0.8756) (250000,0.8626) (500000,0.8513) (1000000,0.8436)};
    \node[font=\sffamily\tiny, color=ourline!80, anchor=north east]
      at (rel axis cs:1,1) {$L = 0.814 + 3.87\,D^{-0.35}$};
  \end{axis}
  \begin{axis}[scal, xmode=log, datax, comp, name=aC, width=3.8cm, title={Competency},
      at={($(aL.east)+(1.05cm,0)$)}, anchor=west]
    \addplot[fit, domain=12000:1.3e6, samples=2] {\compIntercept + \compFitSlope*log10(x)};
    \addplot[ours, only marks] coordinates {
      (15625,\compSixteen) (31250,\compThirtyOne) (62500,\compSixtyTwo)
      (125000,\compOneTwentyFive) (250000,\compTwoFifty)
      (500000,\compFiveHundred) (1000000,\compMillion)};
    \node[font=\sffamily\tiny, color=ourline!80, anchor=south east]
      at (rel axis cs:1,0) {$+\compSlope$ per $10\times$ data, $R^2 = \compRsq$};
  \end{axis}
  \begin{axis}[comp, base, name=aCb, at={($(aC.east)+(0.15cm,0)$)}, anchor=west,
]
    \baselinepts{\compGameScaling}{\compScript}{\compOpen}{\compLumine}
  \end{axis}
  \begin{axis}[scal, xmode=log, datax, like, name=aH, width=3.8cm,
      title={Human likeness (\%)}, at={($(aCb.east)+(0.85cm,0)$)}, anchor=west]
    \addplot[ours] coordinates {(15625,15.5) (31250,15.3) (62500,22.4)
      (125000,24.0) (250000,27.9) (500000,27.9) (1000000,27.2)};
  \end{axis}
  \begin{axis}[like, base, name=aHb, at={($(aH.east)+(0.15cm,0)$)}, anchor=west,
]
    \baselinepts{3.1}{3.1}{7.8}{7.3}
  \end{axis}
  \node[font=\sffamily\tiny, color=baseink, anchor=south]
    at (aCb.north) {Baselines};
  \node[font=\sffamily\tiny, color=baseink, anchor=south]
    at (aHb.north) {Baselines};
  \node[font=\sffamily\tiny, anchor=north, inner sep=0pt]
    at ($(current bounding box.south)+(0,-0.15cm)$) {%
    \tikz\path plot[bgs, mark size=1.5pt] coordinates {(0,0)}; GameScaling-9B\quad
    \tikz\path plot[bsp] coordinates {(0,0)}; Script2Play-4B\quad
    \tikz\path plot[bop] coordinates {(0,0)}; open-p2p 1.2B\quad
    \tikz\path plot[blu] coordinates {(0,0)}; Lumine 2};
\end{tikzpicture}
  \caption{\textbf{Scaling with data.} Results for the 1.2B model trained on 16k to 1M
    hours of gameplay. We report validation loss on held-out sessions,
    the mean competency score over 9 games (\cref{tab:competency})
    and the frequency with which annotators identify the model as human over
    4 games. At the dotted line (50\%), annotators choose the human and
    the agent equally often. Dashed
    lines denote least-squares fits. Baselines are shown to the right of
    the last two panels. Loss and mean competency follow scaling laws.
    Pooled human likeness reaches 28\% at 250k hours and stays at
    27--28\% through 1M hours.
    }
  \label{fig:scaling}
\end{figure*}
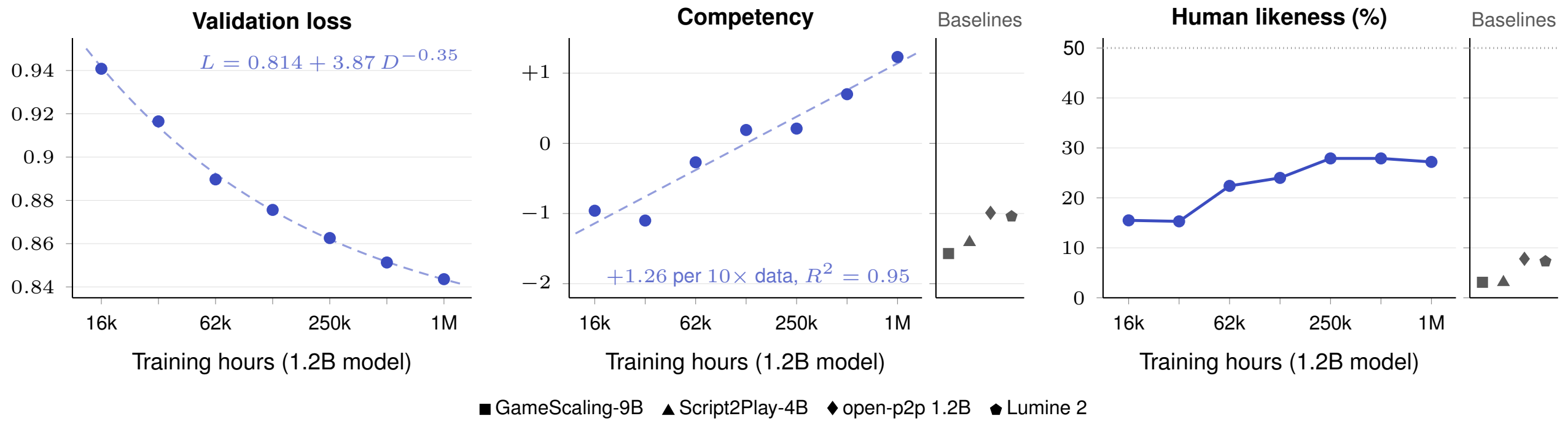

\begin{figure}[t]
\centering

  \includegraphics[width=\linewidth]{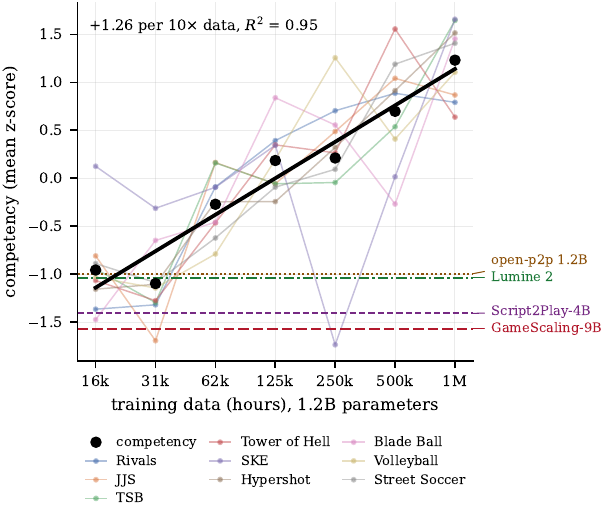}

\caption{\textbf{Competency scales similarly in eight of nine games.}
  For every $10\times$ increase in training data, fitted competency rises
  by 1.25--1.50 score units in those games and by 0.43 in SKE
  (\cref{tab:data_fits}). For each game, we standardize each metric across
  the seven \modelname{} checkpoints and average the standardized metrics
  (\cref{tab:competency_metrics}).
  Thin lines show individual game scores, the black curve shows their
  mean across nine games, and dashed lines show the baselines.}
\label{fig:data_scaling_column}
\end{figure}

\begin{figure}[t]
\centering
\includegraphics[width=\linewidth]{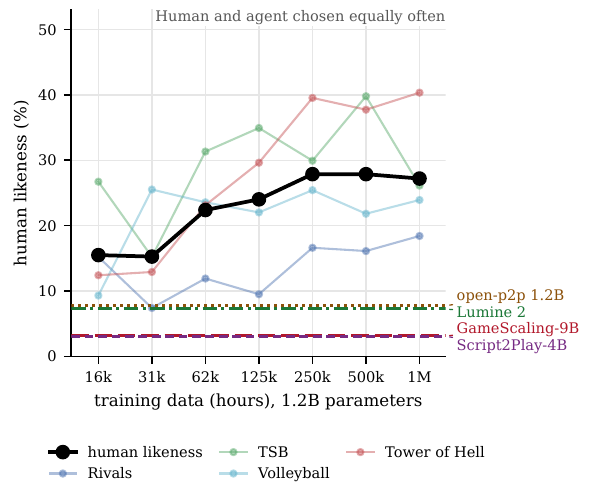}
\caption{\textbf{Gains in human likeness vary by game.}
  From 16k to 1M hours, the rate at which annotators mistake the model
  for the human rises from 12\% to 40\% in Tower of Hell but stays below
  19\% in Rivals (\cref{fig:human_likeness_per_game}). Thin lines show individual
  games, the black curve shows the pooled rate across four games, and
  colored dashed lines show the baselines. At 50\%, annotators choose the
  human and the agent equally often.}
\label{fig:human_likeness_column}
\end{figure}

Developing artificial agents capable of matching and surpassing human performance has been a long-standing objective of artificial intelligence research. Games have provided a particularly useful environment in which to pursue this objective, as the performance of an agent can often be measured unambiguously by whether it wins or loses. However, an agent that wins a match need not play like a human.

This distinction is particularly important in multiplayer games, where agents interact with
people in real time as teammates, opponents or substitutes for absent
players. Both competency and human likeness are also important when agents
are used to test games. Players report a greater sense of presence, flow
and enjoyment when they believe their opponent is
human~\citep{weibel2008playing, ravaja2006spatial, lim2010computer}.
They also rate bots trained to imitate human play as more enjoyable to play
against than scripted bots~\citep{soni2008bots}.

Training foundation models on large and diverse datasets has led to general
capabilities in a range of agentic
domains~\citep{reed2022generalist, black2024pi0, bjorck2025gr00t,
  pi2026pi07}. In language modeling, the reduction in loss with increasing
dataset and model size is predictable~\citep{kaplan2020scaling, hoffmann2022training}.
For a behavior model trained to play multiplayer games, a related question
arises: as we increase the amount of training data, how do competency and
human likeness change?

Recent generalist agents learn from rendered pixels and interact with games
through a keyboard and mouse. Lumine 2 completes the main storylines of AAA
games such as Cyberpunk 2077~\citep{tan2026lumine2}. Gamer solves puzzles and
completes long quests in Honkai: Star Rail~\citep{luo2026gamer}, while NitroGen
and open Pixels2Play play a wide range of games~\citep{magne2026nitrogen, yue2026scaling}.
Measures such as task completion, success rates and kills characterize the
competency of these agents. They do not, however, measure the resemblance
of their play to that of a human. Such comparisons have been made for agents
trained on a single game~\citep{durst2024mlmove, farhang2024humanlike}.
Open Pixels2Play counts errors uncharacteristic of human play to compare
models of different sizes~\citep{yue2026scaling}. No such comparison between
a multi-game agent and human players has been reported. Evidence of competency
against human opponents is also anecdotal, as in the case of Lumine 2
reaching the second round of Fall Guys.

Scaling studies of behavior models have focused on loss or task success.
Power-law relationships between loss, dataset size and model size have
been reported for up to 8.6 years (about 75{,}000 hours) of Bleeding
Edge~\citep{pearce2024scaling}, for Atari and NetHack~\citep{tuyls2024scaling}
and across commercial games~\citep{yue2026scaling, zhang2026scaling}.
Similar observations have been made for driving and robot manipulation
using hundreds of thousands of hours of data~\citep{baniodeh2025scaling, generalist2025gen0}.
How human likeness scales with data remains unmeasured.

In this work we present \modelname{}, a behavior model that observes the
3D world through the scene graph rather than through rendered pixels.
The scene graph is the hierarchy of objects and properties by which the game
engine represents the world. We train our model by imitation learning on
1M hours of human gameplay across 16 Roblox games. All Roblox
games share one engine and one scene-graph representation. The same input
interface thus applies to over 14 million active games, played by an average
of 127 million daily active users~\citep{roblox2026annual}. Although
\modelname{} uses the same keyboard and mouse interface as a human player,
it can run on game servers without rendering. The engine can record the state
and actions in each session, making it possible to collect training data
at this scale. Our contributions are as follows:

\paragraph{(1) A data scaling law for competency.}
As we increase the training set from 16k to 1M hours, validation loss
follows a power law with an offset and fitted competency increases by
\compresult{$\compSlope$} score units for every $10\times$ increase in data
(\cref{sec:scaling,sec:scaling_details}).
At 1M hours, this is the largest scaling study of game-playing agents,
with about $13.3\times$ as much data as the largest previous study in
games~\citep{pearce2024scaling}.

\paragraph{(2) The first measurement of how human likeness changes with data.}
In a blind test, we ask annotators to watch pairs of 10-second clips, one showing
the model and the other a human player, and select the clip they believe
shows the human. Over 4 games, they provide 63{,}500 responses. A score of
50\% corresponds to chance performance.
Across the four games, annotators select the model in 15\% of trials
at 16k hours of training data and 27--28\% at 250k to 1M hours.
For four recent game agents, the corresponding rates are 3--8\%.
We describe the full protocol in \cref{sec:eval_metric} to facilitate
comparison with other agents.

\paragraph{(3) Real-time play under network and client stress.}
Our inference protocol pipelines prediction with gameplay and schedules
each subaction by its timestamp (\cref{sec:inference}). At a target
end-to-end latency of 100\,ms, \modelname{} wins 48\% of its 1v1 matches
in Rivals against a copy of itself running our protocol without added
delay. Executing predictions on arrival against the same opponent yields
a win rate of just 12\%. Variable added delay and reduced frame rates
impair performance, though our protocol still outperforms play on arrival
under both conditions (\cref{sec:stress}).

\Cref{sec:scaling} summarizes the scaling laws, \cref{sec:method} describes
the data and model, and \cref{sec:evaluation} presents the experimental results.

\section{Scaling with Data}
\label{sec:scaling}

We train the same 1.2B architecture for one epoch on each of seven nested
training sets, doubling the data from about 16k to 1M hours
(\cref{sec:results_setup}). We consider three measures.
\emph{Validation loss} is the normalized imitation loss in \cref{eq:loss},
evaluated on held-out sessions. To measure \emph{competency}, we standardize
each metric across the seven checkpoints, then average within each game
and across the nine games.
To assess \emph{human likeness}, we show annotators a pair of clips in a blind
test, one of a model and one of a human player. We report how often they
identify the model as the human across 4 games (\cref{sec:eval_metric}).
\Cref{fig:scaling} summarizes the results and compares our model with four
recent game agents. We make the following observations:
\begin{itemize}
  \item Validation loss follows a power law in training hours $D$,
        $L = 0.814 + 3.87\,D^{-0.35}$.
  \item The fitted competency score increases by \compresult{$\compSlope$}
        units per $10\times$ increase in training data
        (\compresult{$R^2 = \compRsq$}). With \compresult{62k}
        hours or more, our model outperforms all baselines on this measure.
  \item Pooled human likeness rises from 15\% at 16k hours to 28\% at
        250k hours and stays at 27--28\% through 1M hours. Trends vary
        by game (\cref{fig:human_likeness_column}). At every training set size,
        annotators identify our model as human more often than any of the
        baselines, for which the corresponding rates are 3--8\%. To our
        knowledge, this is the first measurement of how human likeness
        varies with the amount of training data.
\end{itemize}

\section{Related Work}
\label{sec:related_work}

\paragraph{Generalist game agents.}
Reinforcement learning has enabled agents to attain expert or superhuman
performance in individual games using interfaces and rewards specific to each
game~\citep{mnih2015human, berner2019dota, vinyals2019grandmaster,
  wurman2022outracing}. In contrast, generalist agents learn from human
gameplay and use the same interface as the player. VPT~\citep{baker2022video}
uses an inverse dynamics model to infer actions for 70{,}000 hours of Minecraft video.
SIMA~\citep{raad2024scaling, sima2025sima2} follows language instructions
across commercial 3D games, and Game-TARS~\citep{wang2025game} pretrains a
vision--language model on over 500B tokens with keyboard--mouse actions.
Pixels2Play~\citep{yue2025pixels2play, yue2025learning} trains a single
model across Roblox and MS-DOS games. The authors of open Pixels2Play~\citep{yue2026scaling}
released 8{,}300 hours of gameplay with recorded keyboard and mouse actions.
NitroGen~\citep{magne2026nitrogen} extracts gamepad actions from input
overlays in 40{,}000 hours of video spanning more than 1{,}000 games.
Lumine 2~\citep{tan2026lumine2}, trained on over 10{,}000 hours across 134
games, completes entire AAA storylines. Gamer~\citep{luo2026gamer} further
incorporates instruction tuning and online reinforcement learning.

These agents observe pixels. Agents that observe objects instead typically
rely on an interface specific to a single game, as in
AlphaStar~\citep{vinyals2019grandmaster}, or to a single game
framework~\citep{woof2018learning}. \modelname{} reads the scene graph
common to all Roblox games, enabling a single observation interface
across games.

Prior evaluations focus primarily on task completion and success rates
in single-player games. Real-time multiplayer play introduces additional
timing constraints. Whereas Lumine~2 treats an overrun of its 200\,ms
step as an isolated delay, our inference protocol accommodates sustained
latency within its 100\,ms budget (\cref{sec:inference,sec:stress}).

\paragraph{Scaling laws for behavior models.}
In language modeling, loss follows power laws as a function of dataset
and model size~\citep{kaplan2020scaling, hoffmann2022training}. In games,
\citet{tuyls2024scaling} find that imitation loss and return scale smoothly
with compute in Atari and NetHack. \citet{pearce2024scaling} fit scaling
laws for behavior cloning and world modeling using 8.6 years (about
75{,}000 hours) of Bleeding Edge, a 4v4 multiplayer game. Open Pixels2Play
fits test loss as a function of dataset size using about 7{,}000 hours
and models with up to 1.2B parameters~\citep{yue2026scaling}.
\citet{zhang2026scaling} vary the amount of training data (up to 1{,}600
hours), game diversity and model size (0.8B to 27B). They find that loss on
distant unseen games does not follow a scaling law. In VPT, new capabilities
emerge as the amount of data increases from 1 to 70{,}000
hours~\citep{baker2022video}.

Outside games, power laws describe the loss of motion forecasting and
planning models trained on about 447{,}000 hours of driving~\citep{baniodeh2025scaling}.
GEN-0 fits power laws to over 270{,}000 hours of robot manipulation~\citep{generalist2025gen0}.
Data scaling laws have also been observed in robot imitation~\citep{lin2025data}.
These studies consider loss or task success. None measures how human
likeness scales with data.

\paragraph{Human-like agents.}
Rewarding skill does not yield human-like behavior~\citep{mcilroy2020aligning}.
In Turing tests for game agents, judges distinguish bots from human
players~\citep{hingston2009turing}. Subsequent work has employed similar
tests to assess navigation~\citep{devlin2021navigation}, movement in
Counter-Strike~\citep{durst2024mlmove} and play in a third-person
shooter~\citep{farhang2024humanlike}, in each case within a single game.
In open Pixels2Play, blinded evaluators count errors uncharacteristic of
human play in DOOM, Quake and two Roblox games. The study reports a
preference for larger models~\citep{yue2026scaling}. The comparison,
however, is between models. We compare our model directly with human
players across 4 games and measure how human likeness varies with the
amount of training data.

\section{Method}
\label{sec:method}

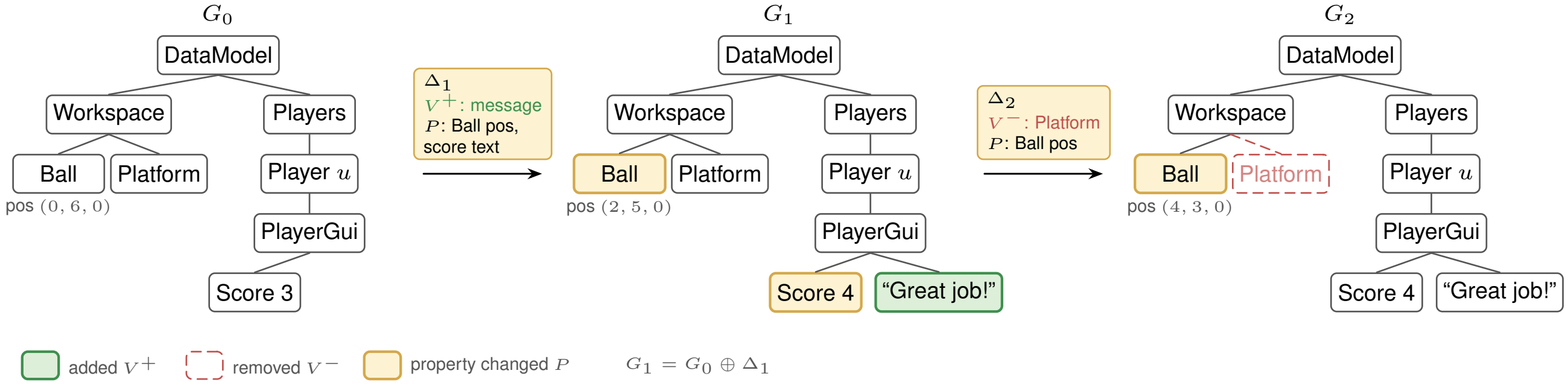
\begin{figure*}[t]
  \centering
  \begin{tikzpicture}[mfig]
  \tikzset{
    obj/.style={tensor, minimum height=4.2mm, minimum width=10mm, inner xsep=2pt},
    added/.style={obj, fill=learnfill, draw=condcolor, line width=0.8pt},
    removed/.style={obj, draw=selfcolor, densely dashed, text=selfcolor!70},
    changed/.style={obj, fill=opfill, draw=opdraw, line width=0.8pt},
    par/.style={line width=0.5pt, draw=inkgray},
    gone/.style={par, draw=selfcolor, densely dashed},
    delta/.style={op, align=left, font=\sffamily\tiny, inner ysep=2pt}}

  \newcommand{\frametree}[8]{%
    \begin{scope}[frameshift]
      \node[ztitle, anchor=south] at (2.00,2.85) {#2};
      \node[obj] (dm#1) at (2.00,2.55) {DataModel};
      \node[obj] (ws#1) at (0.80,1.90) {Workspace};
      \node[obj] (pl#1) at (3.00,1.90) {Players};
      \node[#3] (ball#1) at (0.25,1.25) {Ball};
      \node[#4] (plat#1) at (1.35,1.25) {Platform};
      \node[obj] (pu#1) at (3.00,1.25) {Player $u$};
      \node[obj] (gui#1) at (3.00,0.60) {PlayerGui};
      \node[#5] (score#1) at (2.40,-0.05) {#7};
      \node[#6] (msg#1) at (3.75,-0.05) {``Great job!''};
      \draw[par] (dm#1.south) -- (ws#1.north);
      \draw[par] (dm#1.south) -- (pl#1.north);
      \draw[par] (ws#1.south) -- (ball#1.north);
      \draw[platedge] (ws#1.south) -- (plat#1.north);
      \draw[par] (pl#1.south) -- (pu#1.north);
      \draw[par] (pu#1.south) -- (gui#1.north);
      \draw[par] (gui#1.south) -- (score#1.north);
      \draw[msgedge] (gui#1.south) -- (msg#1.north);
      \node[note, anchor=north] at (ball#1.south) {#8};
    \end{scope}}

  \tikzset{frameshift/.style={}, platedge/.style={par},
    msgedge/.style={draw=none}}
  \frametree{a}{$G_0$}{obj}{obj}{obj}{obj, opacity=0}%
    {Score 3}{pos $(0, 6, 0)$}
  \tikzset{frameshift/.style={xshift=6.15cm}, msgedge/.style={par}}
  \frametree{b}{$G_1$}{changed}{obj}{changed}{added}%
    {Score 4}{pos $(2, 5, 0)$}
  \tikzset{frameshift/.style={xshift=12.30cm}, platedge/.style={gone}}
  \frametree{c}{$G_2$}{changed}{removed}{obj}{obj}%
    {Score 4}{pos $(4, 3, 0)$}

  \draw[flow] (4.25,1.25) -- (5.55,1.25);
  \node[delta, anchor=south] at (4.90,1.40)
    {$\Delta_1$\\
     {\color{condcolor}$V^{+}$: message}\\
     $P$: Ball pos,\\ score text};
  \draw[flow] (10.40,1.25) -- (11.70,1.25);
  \node[delta, anchor=south] at (11.05,1.40)
    {$\Delta_2$\\
     {\color{selfcolor}$V^{-}$: Platform}\\
     $P$: Ball pos};

  \node[added, minimum width=4mm, minimum height=3mm] at (0.05,-0.85) {};
  \node[note, anchor=west] at (0.30,-0.85) {added $V^{+}$};
  \node[removed, minimum width=4mm, minimum height=3mm] at (1.85,-0.85) {};
  \node[note, anchor=west] at (2.10,-0.85) {removed $V^{-}$};
  \node[changed, minimum width=4mm, minimum height=3mm] at (3.80,-0.85) {};
  \node[note, anchor=west] at (4.05,-0.85) {property changed $P$};
  \node[note, anchor=west] at (6.40,-0.85)
    {$G_1 = G_0 \oplus \Delta_1$};
\end{tikzpicture}
  \caption{A session consists of an initial scene graph and a sequence of
    deltas. Each delta records object additions ($V^{+}$), object removals
    ($V^{-}$), and changes in property values ($P$). In this example, the
    ball moves, the score text changes, a ``Great job!'' message appears,
    and a platform disappears. We record $G_0$ and the deltas
    (\cref{eq:session}).}
  \label{fig:overview}
\end{figure*}

\subsection{Environment and Data}
\label{sec:overview}

\paragraph{Environment.}
Game engines, 3D graphics tools, and robot perception systems represent a 3D
world as a scene graph: a hierarchy of objects with typed properties. Unity,
Unreal, and Godot use this representation for level hierarchies. In this work we
use Roblox, where all games share one engine, one scene graph representation,
and one set of input devices. The games differ in their rules, maps, and
goals, and many players can act simultaneously in the same session.

\paragraph{Scene graph.}
The engine represents the world at frame $t$ as a scene graph
$G_t = (V_t, E^{P}_t \cup E^{A}_t)$ of objects and their relationships
(\cref{fig:overview}). Each node $v \in V_t$ is an object with a persistent
identifier, a type $c(v)$, and typed properties $p_t(v, k)$ for property
names $k$. Property types include strings, integers, vectors, and poses,
each a rotation $R \in \mathrm{SO}(3)$ and a position $x \in \mathbb{R}^3$. Parent edges $E^{P}_t$
connect each non-root object to its parent and form a tree. Attachment edges
$E^{A}_t$ connect objects that are otherwise related, such as objects joined
to each other. Each player $u$ is also an object, $v_u \in V_t$. In robotics,
scene graphs organize perceptual information into layers of objects, places,
and people~\citep{armeni2019scene, rosinol2020dynamic}. Scene graphs are also
used to synthesize training data for visual generation~\citep{gao2024generateanyscene}.
Here we use the exact scene graph maintained by the engine rather than
estimating it from sensor data.

\paragraph{Sessions.}
Successive scene graphs differ by a delta
$\Delta_t = (V^{+}_t, V^{-}_t, P_t)$: the objects added, the objects
removed, and the property values changed at frame $t$. Since edges are
properties that reference other objects, $P_t$ also records changes to
edges. Applying the delta yields $G_t = G_{t-1} \oplus \Delta_t$. Frame $t$
occurs at clock time $\tau_t$, and each player $u$ issues input events
$a_{u,t}$ during that frame. We represent a session of $N$ frames as
\begin{equation}
  S = \left(G_0,\; \left(\tau_t,\; \Delta_t,\; \{a_{u,t}\}_{u}\right)_{t=1}^{N}\right).
  \label{eq:session}
\end{equation}

\paragraph{Problem.}
An agent controls one player $u$ in a game session. Since the interval
$\tau_{t+1} - \tau_t$ between successive frames varies during play, we index
time on a regular grid of ideal timestamps. Each grid slot lasts
$T_{\text{grid}} \approx 16.7$\,ms (60\,Hz), and each inference interval $i$ spans
$K$ grid slots ($K = 6$ for $T_{\text{inf}} = 100$\,ms). The state
$s_{u,i}$ is the agent's observation of the scene graph from the player's
perspective at the start of inference interval $i$ (\cref{sec:model}). A
subaction $a_{u,i,j}$ is the input scheduled for grid slot $j$ of inference
interval $i$: the pressed keys and mouse buttons, the relative mouse movement
and scroll, and the absolute cursor position. The action
$a_{u,i} = (a_{u,i,0}, \dots, a_{u,i,K-1})$ is the sequence of subactions for
one inference interval.

\paragraph{Objective.}
Our aim is for the agent to act as a human player would in the same
situation. We train a behavior model $\pi_\theta$ by imitation learning on
a dataset $\mathcal{D}$ of human game sessions sampled on the same grid.
Given the states of the last $M+1$ inference intervals and the actions
through the interval in progress, $\pi_\theta$ predicts the next action.
The conditional log-likelihood of the recorded actions across all players is
\begin{equation}
  \sum_{S \in \mathcal{D}} \sum_{u,i}
  \log \pi_\theta\left(a_{u,i} \mid s_{u,i-M-1:i-1},\,
  a_{u,i-M:i-1}\right).
  \label{eq:objective}
\end{equation}
The most recent action $a_{u,i-1}$ is still being applied when the model
predicts $a_{u,i}$. We use the recorded action during training and the
sampled plan during play (\cref{sec:inference}). We optimize the normalized,
regularized loss in \cref{eq:loss}.

\paragraph{Data.}
\label{sec:data}
We collected approximately one million hours of human gameplay across
16 Roblox games (\cref{fig:data_distribution}). Five games account for
81\% of the recorded hours retained after preprocessing: The Strongest
Battlegrounds, Jujutsu Shenanigans, Volleyball Legends, Rivals, and
Blade Ball. For each frame, we query the engine for the delta
$\Delta_t$, the frame's clock time $\tau_t$, and each player's input events
$a_{u,t}$. We store each session in relational tables indexed by frame
(\cref{fig:schema}). To our knowledge, this is the largest dataset of
gameplay with recorded actions. Prior datasets record actions for over
500 hours of Minecraft~\citep{guss2019minerl}, 8{,}300 hours across
games~\citep{yue2026scaling}, over 10{,}000 hours across 134
games~\citep{tan2026lumine2}, and 8.6 years of Bleeding
Edge~\citep{pearce2024scaling}. Other datasets impute or read actions for 70{,}000 hours
of Minecraft video~\citep{baker2022video} and 40{,}000 hours across
games~\citep{magne2026nitrogen}.

\subsection{Model}
\label{sec:model}

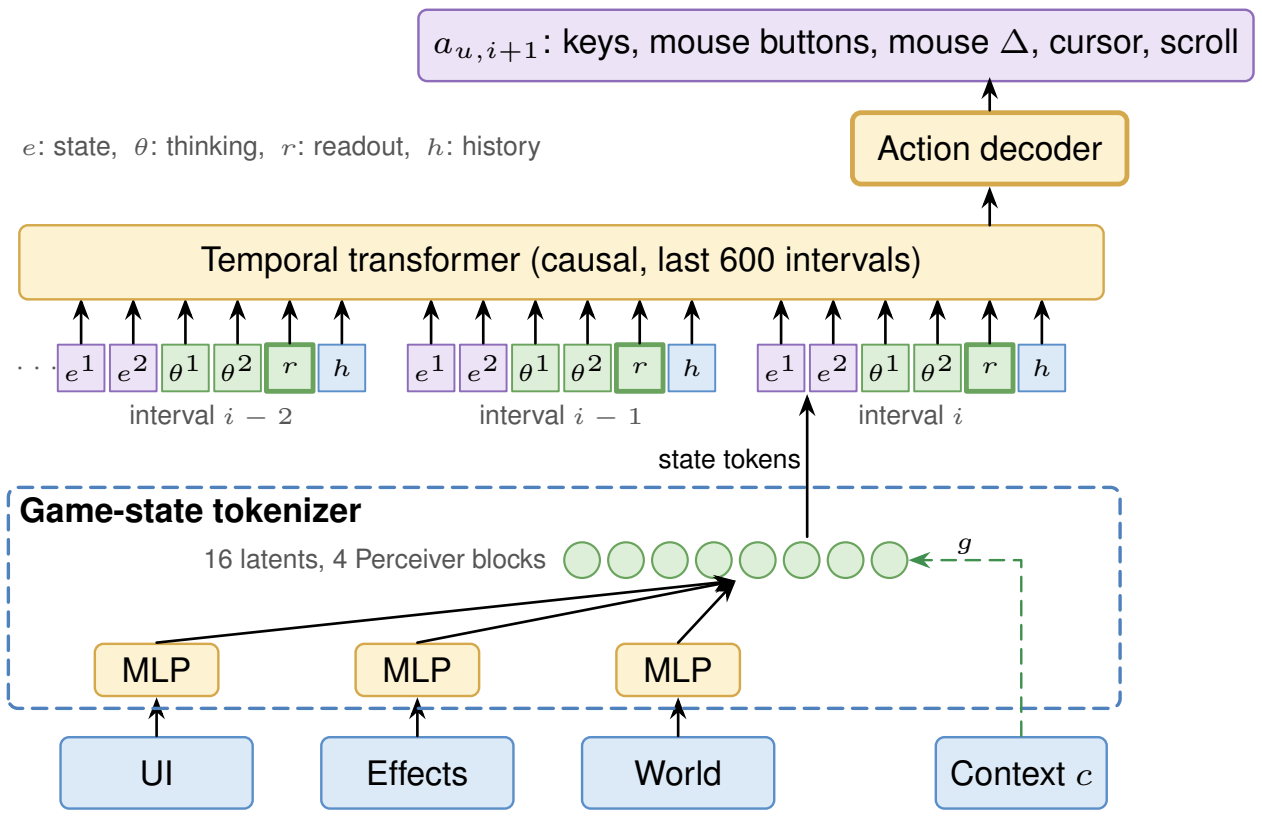
\begin{figure}[t]
  \centering
  \resizebox{\columnwidth}{!}{%
\begin{tikzpicture}[mfig]
  \tikzset{
    kS/.style={sq, minimum size=0.34cm, fill=outfill, draw=outdraw},
    kT/.style={sq, minimum size=0.34cm, fill=learnfill, draw=learndraw},
    kR/.style={sq, minimum size=0.34cm, fill=learnfill, draw=learndraw, line width=1.0pt},
    kH/.style={sq, minimum size=0.34cm, fill=infill, draw=indraw}}

  \foreach \x/\lab in {1.00/UI, 2.90/Effects, 4.80/World} {
    \node[inp, minimum width=14mm] (in-\lab) at (\x,0) {\lab};
    \node[op, minimum width=9mm, minimum height=3.8mm, inner sep=1pt] (mlp-\lab) at (\x,0.75) {MLP};
    \draw[flow] (in-\lab) -- (mlp-\lab);
  }
  \node[inp, minimum width=11.5mm] (ctx) at (7.30,0) {Context $c$};

  \draw[zoom] (-0.08,0.47) rectangle (8.02,2.08);
  \node[ztitle, anchor=north west] at (-0.04,2.05) {Game-state tokenizer};
  \foreach \k in {0,...,7} {
    \node[latenttok] (lat\k) at (4.10+\k*0.32,1.55) {};
  }
  \node[note, anchor=east] at (3.90,1.55) {16 latents, 4 Perceiver blocks};
  \foreach \lab in {UI, Effects, World} {
    \draw[flow] (mlp-\lab.north) -- (4.10+3.5*0.32,1.40);
  }
  \draw[cond] (ctx.north) -- (7.30,1.55) -- node[above, pos=0.5, inner sep=1pt] {\tiny$g$} (lat7.east);

  \node[note] at (0.15,2.95) {$\cdots$};
  \foreach \xo/\lab in {0.45/i-2, 3.00/i-1, 5.55/i} {
    \foreach \j/\kind/\name in {0/kS/e^1, 1/kS/e^2, 2/kT/\theta^1, 3/kT/\theta^2, 4/kR/r, 5/kH/h} {
      \node[\kind] at (\xo+\j*0.38,2.95) {\tiny$\name$};
      \draw[flow] (\xo+\j*0.38,3.13) -- (\xo+\j*0.38,3.46);
    }
    \node[note, anchor=north] at (\xo+0.95,2.74) {interval $\lab$};
  }
  \draw[flow] (5.74,1.72) -- node[left, pos=0.55, inner sep=1pt] {\tiny state tokens} (5.74,2.76);
  \node[op, minimum width=79mm, minimum height=5.4mm] (trunk) at (3.95,3.72)
    {Temporal transformer (causal, last 600 intervals)};

  \node[op, minimum width=20mm, line width=1.0pt] (dec) at (7.07,4.55) {Action decoder};
  \draw[flow] (7.07,3.99) -- (dec);
  \node[outp] (out) at (5.95,5.30)
    {$a_{u,i+1}$: keys, mouse buttons, mouse $\Delta$, cursor, scroll};
  \draw[flow] (dec) -- (7.07,5.07);
  \node[note, anchor=west] at (-0.05,4.55)
    {$e$: state,\ \ $\theta$: thinking,\ \ $r$: readout,\ \ $h$: history};
\end{tikzpicture}}
  \caption{Architecture of \modelname{}. At interval $i$, the game-state
    tokenizer converts the player's observation into two state tokens.
    The temporal transformer combines them with the player's history.
    The action decoder uses the transformer's readout to predict
    $a_{u,i+1}$ for the next interval. \Cref{fig:architecture,fig:policy}
    in \cref{sec:appendix_model} show the components in detail.}
  \label{fig:model_overview}
\end{figure}

In designing \modelname{}, we address three challenges. First, we aim to
model how humans act rather than how they perceive the world. Second, the
model cannot rely on video since it runs alongside game servers that do
not render the world. Third, the same architecture must accommodate different
Roblox games. Object counts vary, maps may be unfamiliar, and a player
may appear in several UI elements.

Human players make decisions based on what they see, what they remember,
and what they infer about other players. Following MLMove~\citep{durst2024mlmove},
we aim to imitate the \emph{effects} of these processes on player behavior
without explicitly modeling the \emph{intermediate steps} that lead to
each action. We therefore train \modelname{} to predict players' recorded
keyboard and mouse inputs without restricting its observations to what
players can see on screen. For example, we give \modelname{} the 3D
positions and orientations of objects that players must infer from
rendered images.

Reading this information directly from the engine's scene graph
(\cref{sec:overview}) also eliminates the need for rendering, allowing
\modelname{} to run alongside game servers. In contrast, video-based behavior
models~\citep{baker2022video, raad2024scaling, magne2026nitrogen,
  yue2026scaling} and robotics foundation models~\citep{zitkovich2023rt,
  kim2024openvla, black2024pi0, pi2026pi07} map images to actions.

Our third challenge is to represent game state consistently across
different games.
Prior agents that read structured game state, such as
MLMove~\citep{durst2024mlmove} and AlphaStar~\citep{vinyals2019grandmaster},
rely on game-specific features. In contrast, \modelname{} uses two interfaces
common to Roblox games: the scene graph for observations and the keyboard
and mouse for actions. We express object poses relative to the camera,
link UI images of the same player with a shared label, and encode variable
numbers of objects into two state tokens.

\paragraph{Model input.}
To make training and inference efficient, \modelname{} processes only a
subset of the scene graph. For player $u$, a feature function $\phi_u$
extracts a context vector and three variable-size sets from the scene
graph $G_t$ at the start of inference interval $i$:
\begin{equation}
  s_{u,i} = \phi_u(G_t) = \left(c_{u,i},\, \mathcal{W}_{u,i},\,
    \mathcal{I}_{u,i},\, \mathcal{F}_{u,i}\right),
  \label{eq:observation}
\end{equation}
where the sets represent bounding boxes of the world geometry in the
camera's view $\mathcal{W}$ (up to 2048 parts), the UI shown to the player
$\mathcal{I}$ (up to 193 elements), and visual effects $\mathcal{F}$ (up
to 512). The context vector $c$ contains the camera's field of view and
viewport, the pointer mode, and the cursor. We express all poses relative
to the camera so that no feature depends on the map's position in world
coordinates. No feature is game-specific (\cref{sec:appendix_model};
\cref{sec:appendix_scene_graph} shows example bounding boxes). We include
each part's material and color. For meshes, textures, UI images, and UI
text templates, we build vocabularies from the training data and learn
an embedding for each entry.

\subparagraph*{\mdseries\itshape Identity.}
A player's avatar may appear in multiple UI elements, such as a portrait
and a leaderboard. We want \modelname{} to recognize that these images
depict the same player without learning persistent player identities.
Player $u$ always receives the label \textsc{self}. For every other
player, we randomly choose one of 256 labels for each sequence and use
it for all images of that player within the sequence (\cref{prop:labels}).
For world geometry, two flags distinguish parts owned by $u$ or by
another player from parts with no known owner.

\paragraph{Model output.}
Every 100\,ms, \modelname{} predicts a distribution over actions
$a_{u,i+1}$ for the next 100\,ms interval. At inference, we sample one
action from this distribution. It consists of six subactions spaced
16.7\,ms apart. Each specifies which keys and mouse buttons are held,
the scroll amount, and either relative mouse movement or absolute cursor
position, depending on the pointer mode.

\paragraph{Model architecture.}
\modelname{} has three components (\cref{fig:model_overview}). A game-state
tokenizer compresses the current observation $s_{u,i}$ into two state
tokens. A causal temporal transformer processes these tokens together
with up to 60 seconds of past observations and actions. An action decoder
uses the transformer's readout to predict the next keyboard and mouse inputs.

\subparagraph*{\mdseries\itshape Game-state tokenizer.}
The tokenizer must combine varying numbers of entities of different types
into a fixed-size representation. Because different entity types have
different features, we encode each entity independently using a
type-specific MLP followed by RMSNorm. We omit embeddings of slot positions
so that the representation is invariant to the order of entities within
each set, as in set
encoders \citep{zaheer2017deep, lee2019set},
object embedding networks for general video games \citep{woof2018learning},
and object-centric tokenizers \citep{bendikas2025oatvla}.

To combine information across entity types, we initialize 16 latents of
width 256 from the global context and refine them using four Perceiver
blocks~\citep{jaegle2021perceiver}. In each block, the latents attend
successively to UI elements, visual effects, and world geometry through
cross-attention. Self-attention and a SwiGLU layer follow
(\cref{fig:architecture}). We condition each sublayer on the global
context using adaLN-Zero~\citep{peebles2023dit}. Finally, two learned
queries extract the state tokens
$e^1_i, e^2_i \in \mathbb{R}^{2048}$ from the latents.

\subparagraph*{\mdseries\itshape Temporal transformer.}
Human actions depend on both the current game state and the history of
play. Following Pixels2Play~\citep{yue2026scaling},
we use a causal transformer to predict the next action from current and
past observations and past actions (\cref{fig:policy}).
The transformer has 24 dense
layers of width 2048 and 16 attention heads. We refer to this architecture
by the transformer's parameter count, 1.2B (\cref{tab:params}).
Each layer attends over $M+1 = 600$ intervals. Step $i$ contributes six
tokens: two state tokens, two thinking tokens, a readout token $r_i$ for
the action decoder, and a history token $h_i$ that embeds $a_{u,i+1}$
for subsequent steps. The attention mask prevents $r_i$ from attending
to $h_i$ so the model cannot see the action it is learning to predict
(\cref{fig:policy_mask}).

\subparagraph*{\mdseries\itshape Action decoder.}
Each predicted action $a_{u,i+1}$ is a chunk of six subactions spanning
a 100\,ms inference interval. To predict these chunks, we extend the
action decoder of Pixels2Play~\citep{yue2026scaling} to encode both which
controls are used and when. Each predicted key or mouse button includes
a six-bit mask indicating when it is held (\cref{eq:composition}).
A five-layer decoder conditioned on the temporal transformer's output
at $r_i$ predicts the action components autoregressively.

\subsection{Real-Time Play}
\label{sec:inference}

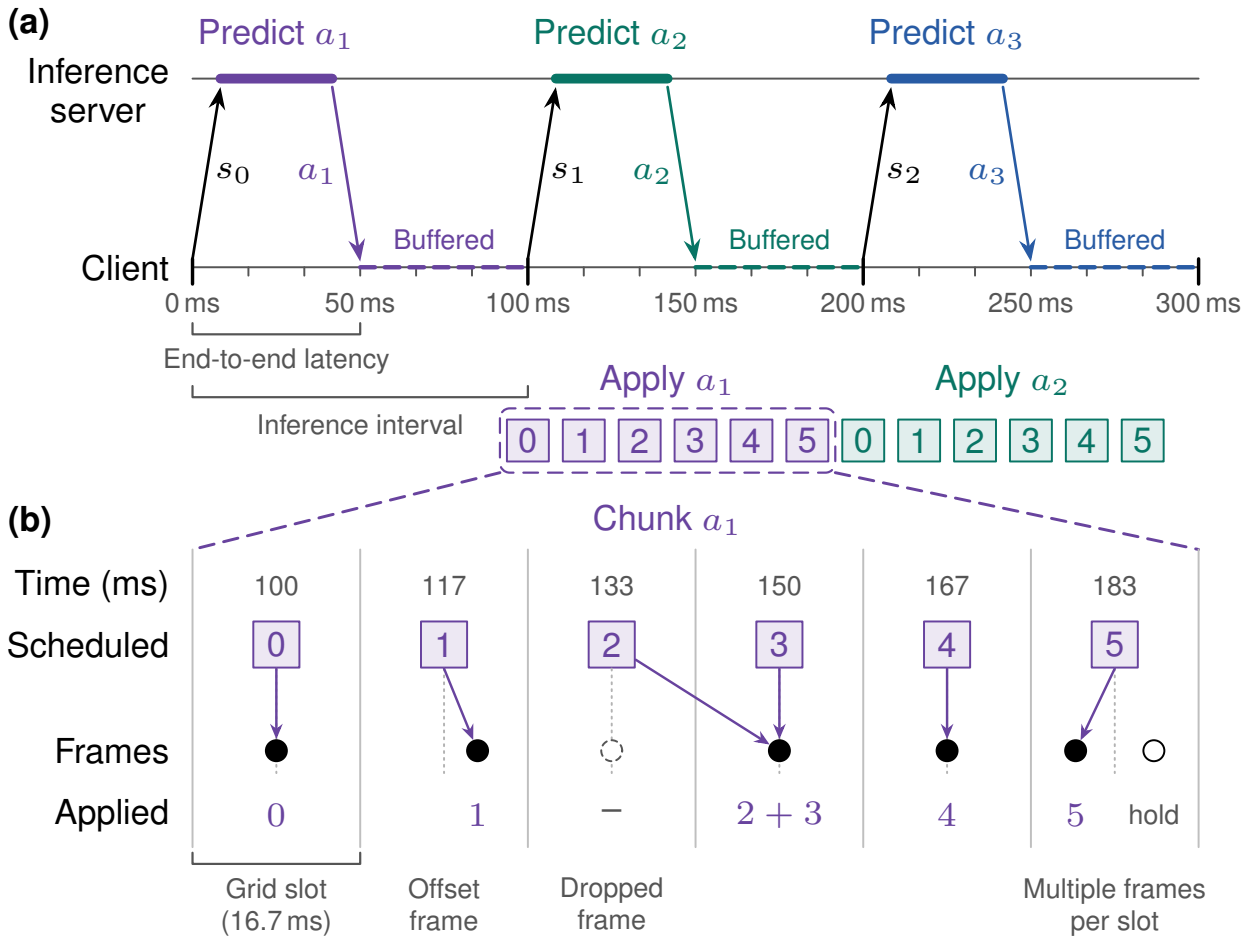
\begin{figure}[t]
  \centering
  \resizebox{\columnwidth}{!}{%
\begin{tikzpicture}[mfig, x=4mm]
  \tikzset{
    panel/.style={font=\sffamily\scriptsize\bfseries, anchor=west},
    row/.style={anchor=east, inner sep=0pt},
    duration/.style={draw=inkgray, line width=0.45pt},
    consume/.style={->, draw=chunkone, line width=0.5pt,
      >={Stealth[length=1.1mm,width=0.9mm]}}}

  \node[panel] at (-3.45,1.74) {(a)};
  \node[row] at (-0.4,1.27) {Inference\\server};
  \node[row] at (-0.4,0) {Client};
  \draw[inkgray] (0,1.35) -- (18,1.35);
  \draw[inkgray] (0,0) -- (18,0);
  \foreach \j in {0,...,18} {
    \draw[inkgray] (\j,0) -- ++(0,-0.06);
  }
  \foreach \j/\t in {0/0,3/50,6/100,9/150,12/200,15/250,18/300} {
    \node[note] at (\j,-0.25) {\t\,ms};
  }
  \foreach \j in {0,6,12,18} {
    \draw[line width=0.7pt] (\j,0.06) -- (\j,-0.12);
  }
  \foreach \i/\chunkid/\col in {0/1/chunkone,1/2/chunktwo,2/3/chunkthree} {
    \begin{scope}[shift={(6*\i,0)}]
      \draw[flow] (0,0.06) -- node[right] {$s_{\i}$} (0.5,1.29);
      \draw[\col,line width=2pt] (0.5,1.35) -- (2.5,1.35);
      \node[text=\col] at (1.5,1.67) {Predict $a_{\chunkid}$};
      \draw[flow,draw=\col] (2.5,1.29) -- node[left,text=\col] {$a_{\chunkid}$} (3,0.04);
      \draw[buffered=\col] (3,0) -- (5.9,0);
      \node[note,text=\col] at (4.5,0.20) {Buffered};
      \ifnum\chunkid<3
        \node[text=\col] at (8.5,-0.82) {Apply $a_{\chunkid}$};
        \foreach \j in {0,...,5} {
          \node[protocol input=\col,minimum size=3mm] at (6+\j,-1.24) {\j};
        }
      \fi
    \end{scope}
  }
  \draw[duration] (0,-0.40) -- (0,-0.48) -- (3,-0.48) -- (3,-0.40);
  \node[note] at (1.5,-0.67) {End-to-end latency};
  \draw[duration] (0,-0.85) -- (0,-0.93) -- (6,-0.93) -- (6,-0.85);
  \node[note] at (3,-1.12) {Inference interval};

  \begin{scope}[yshift=-3mm]
  \draw[zoom,draw=chunkone,line width=0.45pt] (5.5,-0.71) rectangle (11.5,-1.17);
  \draw[zoomlink,draw=chunkone] (5.5,-1.17) -- (0,-1.72);
  \draw[zoomlink,draw=chunkone] (11.5,-1.17) -- (18,-1.72);
  \node[panel] at (-3.45,-1.52) {(b)};
  \node[text=chunkone] at (8.5,-1.51) {Chunk $a_1$};
  \node[row] at (-0.4,-1.98) {Time (ms)};
  \node[row] at (-0.4,-2.40) {Scheduled};
  \node[row] at (-0.4,-3.16) {Frames};
  \node[row] at (-0.4,-3.62) {Applied};
  \foreach \j in {0,...,6} {
    \draw[black!25] (3*\j,-1.72) -- (3*\j,-3.85);
  }
  \foreach \j/\t in {0/100,1/117,2/133,3/150,4/167,5/183} {
    \node[note] at (3*\j+1.5,-1.98) {\t};
    \node[protocol input=chunkone] (sub\j) at (3*\j+1.5,-2.40) {\j};
    \draw[black!30,densely dotted] (sub\j.south) -- (3*\j+1.5,-3.32);
  }
  \foreach \j/\x/\applied in {0/1.5/0,1/5.1/1,3/10.5/2+3,4/13.5/4,5/15.8/5} {
    \node[protocol frame] (frame\j) at (\x,-3.16) {};
    \draw[consume] (sub\j.south) -- (frame\j);
    \node[text=chunkone] at (\x,-3.62) {$\applied$};
  }
  \draw[consume] (sub2) -- (frame3);
  \node[missing frame] at (7.5,-3.16) {};
  \node[inkgray] at (7.5,-3.62) {--};
  \node[protocol frame,fill=white] at (17.2,-3.16) {};
  \node[note] at (17.2,-3.62) {hold};
  \draw[duration] (0,-3.89) -- (0,-3.97) -- (3,-3.97) -- (3,-3.89);
  \node[note,anchor=north] at (1.5,-4.01) {Grid slot\\(16.7\,ms)};
  \node[note,anchor=north] at (4.5,-4.01) {Offset\\frame};
  \node[note,anchor=north] at (7.5,-4.01) {Dropped\\frame};
  \node[note,anchor=north] at (16.5,-4.01) {Multiple frames\\per slot};
  \end{scope}
\end{tikzpicture}}
  \caption{Inference protocol. (a) In this example, the client receives
    $a_1$ at 50\,ms and buffers it until 100\,ms. While the client applies
    $a_1$, the server predicts $a_2$. (b) The six subactions of $a_1$ are
    scheduled 16.7\,ms apart. The frame at 120\,ms falls in the grid slot
    centered at 117\,ms. After the dropped frame at 133\,ms, the client
    combines subactions 2 and 3 at 150\,ms. Two frames share the last grid
    slot. The client applies subaction 5 on the first frame and holds the
    keys and buttons on the second. See \cref{sec:appendix_inference} for
    client and server implementation details.}
  \label{fig:inference_overview}
\end{figure}

During training, we sample game states and human inputs on a regular
time grid. Our protocol aims to preserve this regularity during inference.
The client and inference server both use the client's clock as their
time reference, so they need not synchronize their clocks. A common
time reference alone is insufficient, however. We must address three
additional challenges.

\paragraph{Latency.} It takes time to transmit the game state from the
client to the inference server, run inference, and return the predicted
action to the client. To hide this \emph{end-to-end latency}, we use
pipeline parallelism. As in prior work on real-time robot
control~\citep{black2025rtc, shukor2025smolvla}, the server predicts the
next action while the client executes the current one. The client buffers
the prediction until the start of the next inference interval, giving
the server and network up to 100\,ms to deliver it
(\cref{fig:inference_overview}a).

\paragraph{Frequency mismatch.} To limit computational cost, we run
inference at 10\,Hz. However, the game typically runs at 60\,FPS, and
human players can change their inputs on every frame. To preserve this
temporal resolution, we use action chunking, as in robot imitation
learning and models of human motor control~\citep{zhao2023act, bye2009bump}.
Each 100\,ms inference interval contains six 16.7\,ms grid slots, with
one predicted subaction per slot.

\paragraph{Timing variability.} Client frames may arrive early, late, or
not at all. Inference time and network delays also vary, so predictions
may arrive after some subactions were scheduled to begin. The client and
server handle four types of timing irregularities:
\begin{itemize}
  \item \textbf{Offset frame.} The client and server assign each frame to
        the grid slot nearest its timestamp on the client's clock. Each
        16.7\,ms slot is centered on its scheduled timestamp, so a frame
        a few milliseconds early or late still maps to the same slot
        (\cref{fig:inference_overview}b).
  \item \textbf{Dropped frame.} On the next frame, the client combines the
        buffered subactions due since the last frame. The server fills the
        empty grid slot with the held keys and buttons.
  \item \textbf{Multiple frames per slot.} The client applies the subaction
        on the first frame and holds the keys and buttons on subsequent
        frames in the same slot. The server keeps the first reported subaction.
  \item \textbf{Late or lost message.} The client discards predicted
        subactions for slots it has already processed. If no prediction
        arrives, it holds the previous keys and buttons. The server starts
        inference as soon as it receives the first available state update
        for an interval, even if the first scheduled update is missing.
        If it receives no update for that interval, it skips that inference
        step.
\end{itemize}

\section{Results}
\label{sec:evaluation}

We first describe the training runs and evaluation metrics (\cref{sec:results_setup}).
We then examine the scaling laws in detail (\cref{sec:scaling_details}) and
evaluate real-time play under network and frame-rate stress (\cref{sec:stress}).

\subsection{Setup and Metrics}
\label{sec:results_setup}
\label{sec:eval_metric}

\paragraph{Training runs.}
We hold out 1\% of recordings (about 10{,}000 hours) for validation
before subsampling. From the remaining 1M hours, we construct six nested
subsets by uniformly sampling game instances at rates of
$1/2, 1/4, \ldots, 1/64$. We train the same 1.2B architecture
(\cref{sec:model}) from scratch for one epoch on each subset and on the
full training set. With a fixed global batch size, the number of optimizer
steps thus grows with the amount of data (\cref{tab:hparams}).
We fit a power law plus a constant to validation loss as a function of
training hours $D$ and regress competency on $\log_{10} D$.

\paragraph{Baselines.}
We compare the seven checkpoints with four recent game agents using
the same keyboard and mouse interface: GameScaling-9B~\citep{zhang2026scaling},
Script2Play-4B~\citep{liu2026game}, open-p2p 1.2B~\citep{yue2026scaling}, and
Lumine~2~\citep{tan2026lumine2}.
We trained \modelname{} on all nine evaluation games. GameScaling and
open-p2p each list three of these games in their training data: Rivals,
Blade Ball, and Hypershot. Neither Script2Play nor Lumine~2 reports
training on any of the nine. This difference may give \modelname{} an
advantage in both competency and human likeness.

\paragraph{Validation loss.} We evaluate the normalized imitation loss
in \cref{eq:loss} on the same held-out sessions for all seven checkpoints.

\paragraph{Competency.} We compare the seven \modelname{} checkpoints and
four baselines across nine games. We use 1v1 matches in Rivals and Blade
Ball, shared private servers in Jujutsu Shenanigans (JJS), The Strongest
Battlegrounds (TSB), and Tower of Hell, and solo runs in Speed Keyboard
Escape (SKE). Hypershot, Volleyball, and Street Soccer use team formats
(\cref{tab:competency_metrics}).

For each metric we subtract the mean across the seven \modelname{}
checkpoints and divide by their standard deviation. We use these same
statistics for the four baselines. We average the standardized metrics
within each game, then average the nine game scores to obtain competency.
Each game has weight $1/9$, split equally among its metrics. The mean
competency of the seven checkpoints is therefore zero; we do not rescale
the composite to unit variance.
\begin{table*}[t]
\centering
\footnotesize
\caption{Metrics used to compute competency. We standardize each metric
  using the mean and sample standard deviation of the seven 1.2B RoPlay
  checkpoints and apply the same transformation
  to the four external baselines. Higher scores indicate better performance.
  Each game contributes $1/9$ of the total score, divided equally among
  its metrics. The last column gives each metric's weight.}
\label{tab:competency_metrics}
\resizebox{\ifdim\width>\linewidth\linewidth\else\width\fi}{!}{%
\begin{tabular}{l p{3.2cm} l p{6.2cm} r}
\toprule
\textbf{Game} & \textbf{Format} & \textbf{Metric} & \textbf{Definition} & \textbf{Weight} \\
\midrule
Rivals & 1v1 matches & K/D & kills / deaths, pooled over all matches & 1/27 \\
 & & accuracy & hits / shots fired & 1/27 \\
 & & damage / shot & damage dealt / shots fired & 1/27 \\
\midrule
JJS & free-for-all, all bots on one server & K/D & kills of other bots / deaths & 1/18 \\
 & & damage / hour & damage dealt per hour of play, as recorded by the game's damage counter & 1/18 \\
\midrule
TSB & free-for-all, all bots on one server & K/D & kills of other bots / deaths & 1/18 \\
 & & damage / hour & damage dealt per hour of play & 1/18 \\
\midrule
Tower of Hell & all bots on one server & max height & highest point reached on each tower as a fraction of its height & 1/9 \\
\midrule
SKE & solo play & mean distance & distance traveled per life (studs) & 1/9 \\
\midrule
Hypershot & 12v12 team deathmatch with game AI & K/D & kills / deaths & 1/18 \\
 & & damage / hour & damage dealt per hour of play & 1/18 \\
\midrule
Blade Ball & 1v1 rounds & K/D & eliminations credited to the agent's ball / deaths & 1/9 \\
\midrule
Volleyball & 3v3, one model per team & point share & total points won by the model's team / total points played, pooled across all its matches & 1/9 \\
\midrule
Street Soccer & one evaluated agent per team alongside game AI & goal difference / match & team goals scored minus goals conceded, per match & 1/18 \\
 & & shots on goal / match & the evaluated agent's shots on goal per match & 1/18 \\
\bottomrule
\end{tabular}%
}
\end{table*}

\paragraph{Human likeness.} We ask annotators to view two anonymized clips
and select the one they believe shows a human player, as in Turing tests for game
bots~\citep{hingston2009turing, devlin2021navigation, durst2024mlmove}.
We evaluate four games: Rivals, The Strongest Battlegrounds, Volleyball,
and Tower of Hell.

\subparagraph*{\mdseries\itshape Clip preparation.}
To help annotators judge behavior rather than visual differences, we render
and anonymize footage of human players and all models, including the
baselines, in the same way. Each clip shows 10 seconds of active gameplay.
We select human recordings from the same maps as the model recordings
and include only players who use a keyboard and mouse
(\cref{sec:appendix_human_eval}).

\subparagraph*{\mdseries\itshape Experimental design.}
For each model and game, we construct 500 questions. Of these, 333 compare
a model with a human player. The remaining 167 compare two human players
to check for annotator bias. Within each game, we use the same human
reference clips for all models. We randomize both the order of the
questions and the placement of the two clips in each question.

\subparagraph*{\mdseries\itshape Scoring.}
We measure human likeness as the percentage of responses to model--human
comparisons in which annotators select the model as human, pooled across
games and annotators. A score of 50\% corresponds to chance.

\subsection{Scaling with Data in Detail}
\label{sec:scaling_details}

As we increase the size of the training set, validation loss decreases
from 0.941 to 0.844. We obtain the fit
$L = 0.814 + 3.87\,D^{-0.35}$, where $D$ denotes the number of training hours.
The fitted competency score increases by \compresult{$\compSlope$} units
per $10\times$ increase in training data (\compresult{$R^2 = \compRsq$}).
Validation loss and competency are negatively correlated across the seven
checkpoints (Pearson \compresult{$r = \compCorrelation$}). Similar relationships
have been reported between return and imitation loss in Atari and
NetHack~\citep{tuyls2024scaling} and between closed-loop driving metrics
and training loss~\citep{baniodeh2025scaling}.

Eight of the nine games have similar fitted competency slopes
(\cref{fig:data_scaling_column,tab:data_fits}). SKE has the smallest
slope and the weakest fit (\compresult{$R^2 = 0.08$}).
Excluding SKE gives a competency slope of
\compresult{$+\compSlopeNoSKE$} (\compresult{$R^2 = \compRsqNoSKE$}).

Pooled human likeness (\cref{fig:human_likeness_column}) rises from
15\% at 16k and 31k hours to 22--24\% at 62k and 125k hours and 28\% at
250k hours. From 250k to 1M hours, the pooled rate stays at 27--28\%,
but the individual games follow different trajectories
(\cref{fig:human_likeness_per_game}). In Tower of Hell the score increases
from 12\% at 16k hours to 40\% at 1M hours, whereas in Rivals it remains
below 19\% at every training set size.

\subsection{Real-Time Play Under Stress}
\label{sec:stress}

We test how well our inference protocol tolerates timing disruptions
in 1v1 matches in Rivals. Both players use the same checkpoint. We vary
the protocol and stress condition for one player while the opponent
always runs our protocol without added stress. For each pairing, we
report the tested player's win rate over the first 50 completed matches
as scored by the game (\cref{tab:stress}).

\begin{table}[t]
  \caption{Win rates in Rivals against the same checkpoint running the
    \modelname{} protocol without added stress (\cref{sec:stress}).
    The baseline adds no stress to either player. Delays apply to
    server replies. We report win percentage $\pm$ binomial standard error in percentage
    points ($100\sqrt{p(1-p)/50}$ for win fraction $p$).}
  \label{tab:stress}
  \begin{center}
    \begin{footnotesize}
      \setlength{\tabcolsep}{1pt}
      \begin{tabular*}{\columnwidth}{@{\extracolsep{\fill}}lcccc@{}}
        \toprule
        & \multicolumn{2}{c}{\modelname{}} & \multicolumn{2}{c}{Play on arrival} \\
        \cmidrule(lr){2-3}\cmidrule(lr){4-5}
        & Delay & Win & Delay & Win \\
        Condition & added (ms) & (\%) & added (ms) & (\%) \\
        \midrule
        Baseline             & 0      & 58 $\pm$ 7.0 & 0      & 6 $\pm$ 3.4 \\
        \midrule
        Fixed added delay    & 50     & 48 $\pm$ 7.1 & 56     & 12 $\pm$ 4.6 \\
        Fixed added delay    & 100    & 6 $\pm$ 3.4  & 106    & 8 $\pm$ 3.8 \\
        Variable added delay & 10--90 & 32 $\pm$ 6.6 & 10--90 & 10 $\pm$ 4.2 \\
        \midrule
        5\% update loss      & 0  & 40 $\pm$ 6.9 & 0  & 6 $\pm$ 3.4 \\
        \begin{tabular}{@{}l@{}}5\% update loss\\{}+ fixed delay\end{tabular}
                             & 50 & 40 $\pm$ 6.9 & 56 & 2 $\pm$ 2.0 \\
        40\,FPS client       & 0  & 30 $\pm$ 6.5 & 0  & 10 $\pm$ 4.2 \\
        \bottomrule
      \end{tabular*}
    \end{footnotesize}
  \end{center}
\end{table}

\paragraph{Baseline.}
Our protocol schedules each subaction by timestamp (\cref{sec:inference}).
We compare it with \emph{play on arrival}, where the server runs the
model whenever it is idle. The client ignores timestamps and applies one
subaction per frame starting on the frame when the prediction arrives.

\paragraph{Stress conditions.}
Without added stress, mean end-to-end latency is 50.5\,ms with our
protocol and 44.4\,ms with play on arrival. In the fixed-delay tests,
we choose the added delay for each protocol to target 100\,ms (the
latency budget) or 150\,ms in total. Actual latency varies across frames.
To test jitter, we instead vary the added delay randomly from 10 to
90\,ms per reply. We also drop 5\% of client updates, both with and
without the fixed delay targeting 100\,ms. In a separate test, we reduce
the client's frame rate from 60 to 40\,FPS (\cref{sec:appendix_stress}).

\paragraph{Results.}
With 50\,ms of added delay (100\,ms target), our protocol wins
$48 \pm 7.1$\% of matches, consistent with parity against the
unstressed opponent. With 100\,ms of added delay (150\,ms target),
the win rate falls to 6\%. By then, about three of the six subactions
in each chunk are already late.

With jitter, our protocol wins 32\% of matches, compared with 48\% at
the 100\,ms target. Both tests add 50\,ms of delay on average. Early
replies cannot compensate for late ones: the client buffers early
subactions until they are due but discards those whose slots have
already passed. With 5\% update loss, the win rate is 40\% both without
added delay and at the 100\,ms budget. At 40\,FPS it is 30\%.

Play on arrival wins only 6\% of matches without added stress and at
most 12\% in any condition. The server runs the model 44 times per
second instead of 10, so the model's context advances about
$4.4\times$ as fast as the game.

\section{Conclusion}
\label{sec:conclusion}

We have presented \modelname{}, a behavior model trained by imitation
learning on 1M hours of human gameplay across 16 Roblox games.
From 16k to 1M hours, validation loss and mean competency follow scaling
laws. Eight of nine games show similar fitted gains in competency.
Gains in human likeness vary by game. Across the four games in the
human evaluation, the pooled rate at which annotators mistake \modelname{} for a human
rises from 15\% at 16k hours to 28\% at 250k hours and stays at 27--28\%
through 1M hours. To our knowledge, this is the first measurement of how
human likeness varies with the amount of training data.

\paragraph{Limitations.} Since \modelname{} observes the scene graph of
the Roblox engine rather than pixels, it is restricted to Roblox games.
It cannot play the AAA games completed by pixel-based agents~\citep{tan2026lumine2}.
The model has access to the preceding 60 seconds of play, and annotators
assess 10-second clips. We therefore do not address long-horizon
goals such as completing a storyline. As we fix the model size and
train for one epoch per dataset, our study does not establish the
independent effects of model size or compute on competency and human
likeness. Furthermore, we measure
competency against other models rather than human players.
Although we
process the footage of models and humans in the same way, the models play on
new test accounts, so subtle cues may remain (\cref{sec:appendix_human_eval}).

\paragraph{Beyond games.} Gamepad-style controllers are commonly used for
robot teleoperation~\citep{pettitt2011scalability, hasan2026holistic}.
Gaming skill predicts human performance in screen-guided remote
control~\citep{rosser2007impact, mckinley2011operator}, and pretraining on
gameplay transfers to robots~\citep{choi2026d2e}. We therefore expect our
findings to extend beyond games. We leave the experimental investigation
of this hypothesis to future work.

\bibliography{references}
\bibliographystyle{icml2026}

\newpage
\appendix
\onecolumn
\section{Data, Scene Graph Schema, and Examples}
\label{sec:appendix_scene_graph}

\begin{figure}[htbp]
  \centering
  \resizebox{\linewidth}{!}{%
\begin{tikzpicture}[mfig,font=\sffamily\small]
  \tikzset{
    heading/.style={anchor=west,font=\sffamily\small\bfseries,inner sep=0pt},
    hdr/.style={text=inkgray,font=\sffamily\footnotesize,inner sep=0pt},
    leftlabel/.style={anchor=west,inner sep=0pt},
    rightlabel/.style={anchor=east,inner sep=0pt},
  }
  \node[heading] at (0,0) {(a) Hours of human play by game};
  \node[hdr,anchor=west] at (0,-0.47) {Game};
  \node[hdr,anchor=west] at (4.25,-0.47) {Type};
  \node[hdr,anchor=east] at (10.85,-0.47) {Hours};
  \draw[black!30] (0,-0.69) -- (10.85,-0.69);
  \foreach \x/\tick in {6/0,7.55/100k,9.1/200k} {
    \node[hdr] at (\x,-0.47) {\tick};
    \draw[black!16] (\x,-0.69) -- (\x,-7.42);
  }
  \foreach \game/\genre/\hours [count=\i from 0] in {
    The Strongest Battlegrounds/Fighting/221897,
    Jujutsu Shenanigans/Fighting/198091,
    Volleyball Legends/Sports/145736,
    Rivals/Shooter/141733,
    Blade Ball/Dodgeball/115328,
    Hypershot/Shooter/50706,
    Tower of Hell/Platformer/40405,
    Driving Empire/Driving/30383,
    Murderers vs Sheriffs Duels/Shooter/18374,
    NFL Universe Football/Sports/16173,
    Realistic Street Soccer/Sports/13674,
    Speed Keyboard Escape/Platformer/12192,
    Barry's Prison Run/Platformer/4857,
    Murderer vs Sheriff/Shooter/1617,
    Slime RNG/Simulator/130,
    Classic Crossroads/Combat/32} {
    \begin{scope}[yshift={(-0.93-0.42*\i)*1cm}]
      \node[leftlabel] at (0,0) {\game};
      \node[leftlabel,text=inkgray] at (4.25,0) {\genre};
      \pgfkeys{/pgf/fpu=true,/pgf/fpu/output format=fixed}
      \pgfmathsetmacro{\barwidth}{3.1*\hours/200000}
      \pgfkeys{/pgf/fpu=false}
      \fill[chunkthree] (6,-0.115) rectangle ++(\barwidth,0.23);
      \node[rightlabel] at (10.85,0) {\pgfmathprintnumber[fixed,1000 sep={,}]{\hours}};
    \end{scope}
  }
  \draw[black!25] (11.15,0.15) -- (11.15,-7.42);

  \begin{scope}[xshift=11.5cm]
    \node[heading] at (0,0) {(b) Rivals player level};
    \node[hdr,anchor=west] at (0,-0.47) {Percentile};
    \node[hdr,anchor=east] at (5.45,-0.47) {Level};
    \draw[black!30] (0,-0.69) -- (5.45,-0.69);
    \foreach \pct/\level [count=\i from 0] in
      {10/41,25/82,50/135,75/209,90/288,99/475,99.9/702} {
      \begin{scope}[yshift={(-0.93-0.42*\i)*1cm}]
        \node[rightlabel] at (1,0) {\pct};
        \fill[chunktwo] (1.34,-0.115) rectangle ++({\level*0.00475},0.23);
        \node[rightlabel] at (5.45,0) {\level};
      \end{scope}
    }
  \end{scope}

  \begin{scope}[shift={(11.5,-4.08)}]
    \node[heading] at (0,0) {(c) Nearby object size};
    \node[hdr,anchor=west] at (0,-0.45) {Number of games};
    \foreach \n in {0,2,4,6} {
      \draw[black!18] (0.38,-2.62+0.29*\n) -- (5.18,-2.62+0.29*\n);
      \node[hdr,anchor=east] at (0.23,-2.62+0.29*\n) {\n};
    }
    \foreach \i/\n in {0/3,1/6,2/2,3/5} {
      \fill[chunkone] (0.38+1.2*\i,-2.62) rectangle ++(1.2,0.29*\n);
      \draw[white] (0.38+1.2*\i,-2.62) -- ++(0,0.29*\n);
      \node[text=white] at (0.98+1.2*\i,-2.62+0.145*\n) {\n};
    }
    \foreach \i/\tick in {0/0,1/20,2/40,3/60,4/80} {
      \node[hdr] at (0.38+1.2*\i,-2.86) {\tick};
    }
    \node[hdr] at (2.78,-3.25) {90th percentile of size (studs)};
  \end{scope}
\end{tikzpicture}}
  \caption{Gameplay data and game characteristics. (a) Preprocessing
    retained approximately 1.01M hours across 16 games before the 1\%
    validation split. Panels (b) and (c) use separate samples.
    (b) Player level in 126k Rivals recordings from November 5 to
    December 2 measures progression, not skill. (c) We sample nearby
    objects within a 250-stud radius in three recordings per game.
    Each game contributes one value: the 90th percentile of the objects'
    longest dimensions.}
  \label{fig:data_distribution}
\end{figure}
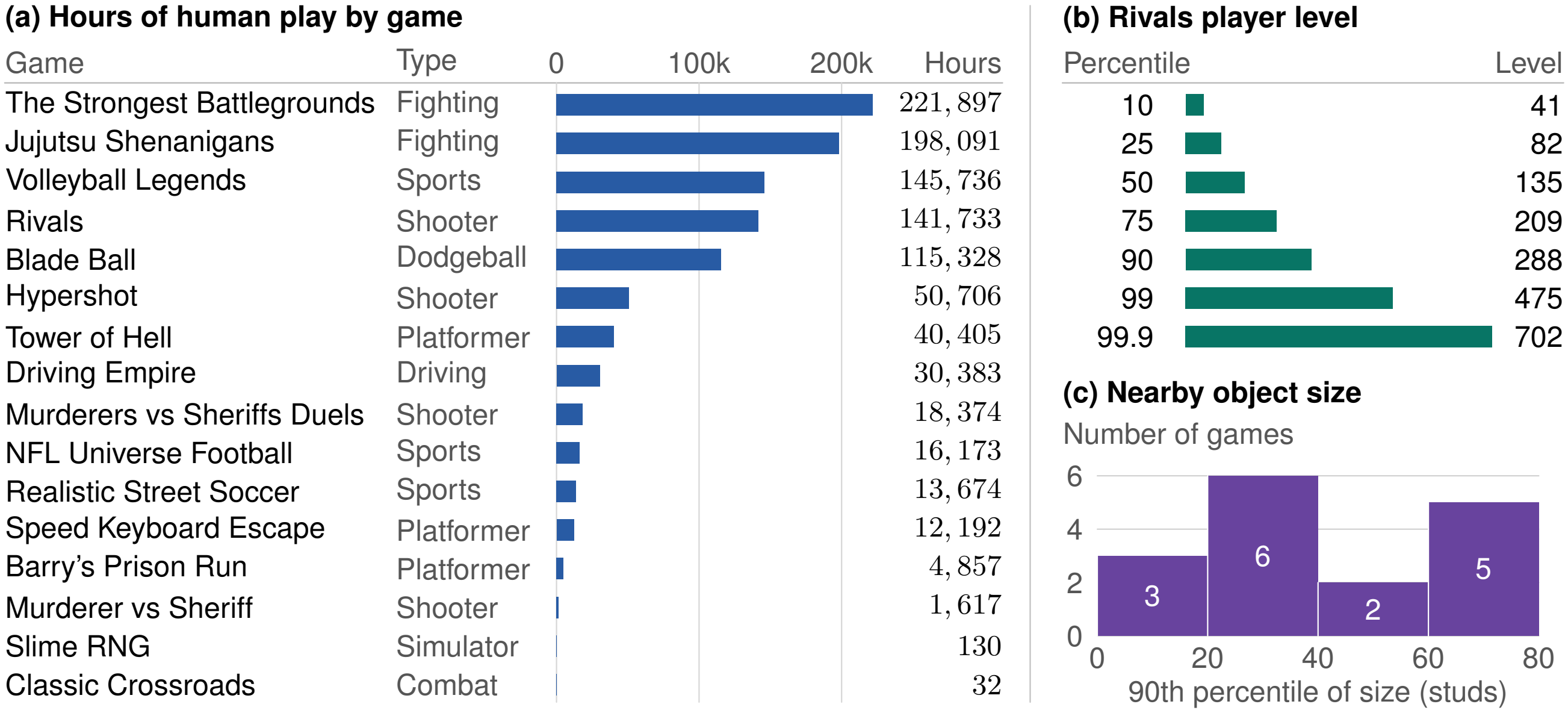

\begin{figure}[h]
  \centering
  \includegraphics[width=\textwidth]{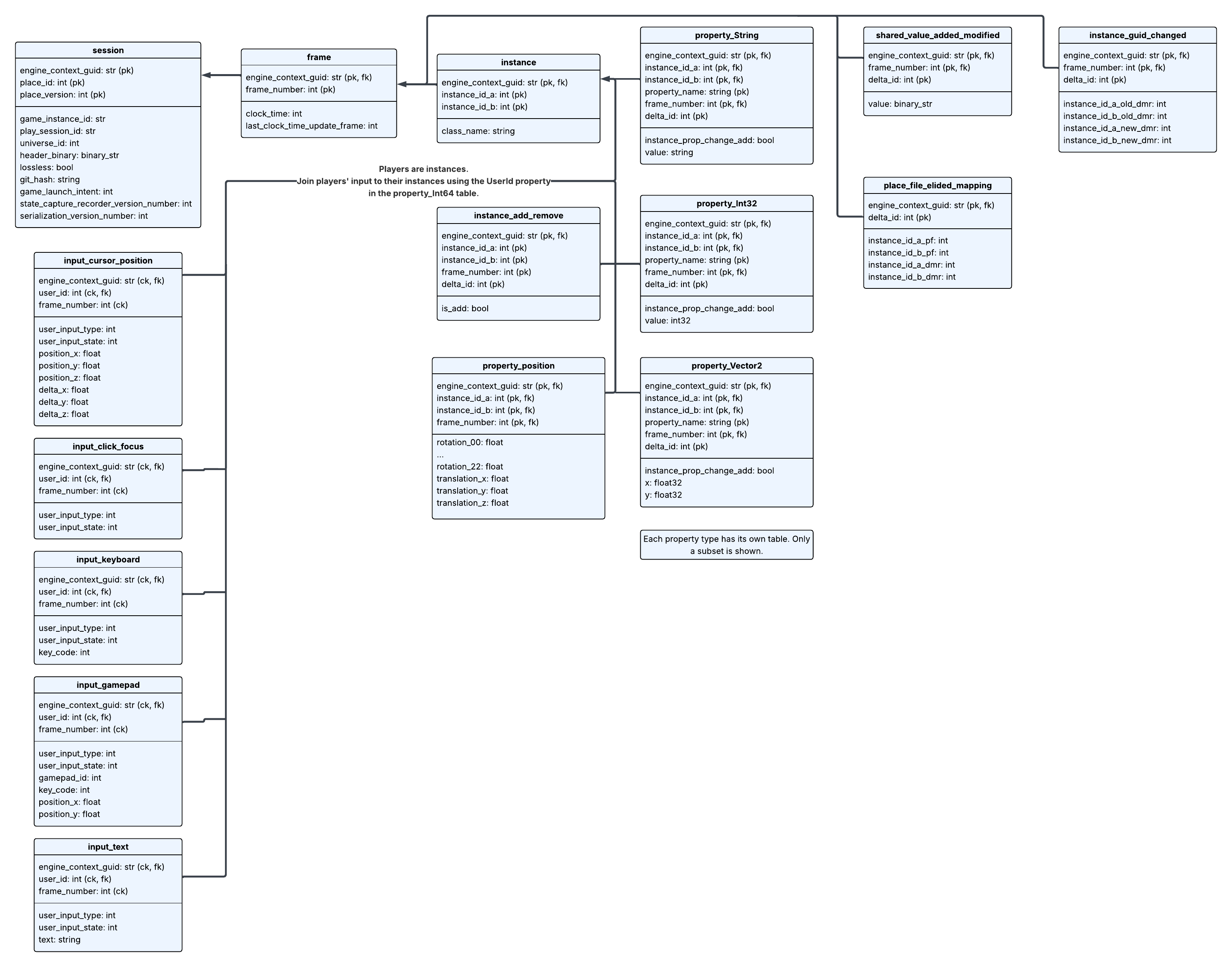}
  \caption{Relational schema for recorded sessions. For each session we
    store objects (instances) and their add/remove events, typed property
    changes per frame, a mapping from frame numbers to clock times, and each
    player's input. The user ID links the input to the player's object.}
  \label{fig:schema}
\end{figure}

\begin{figure}[h]
  \centering
  \includegraphics[width=\textwidth]{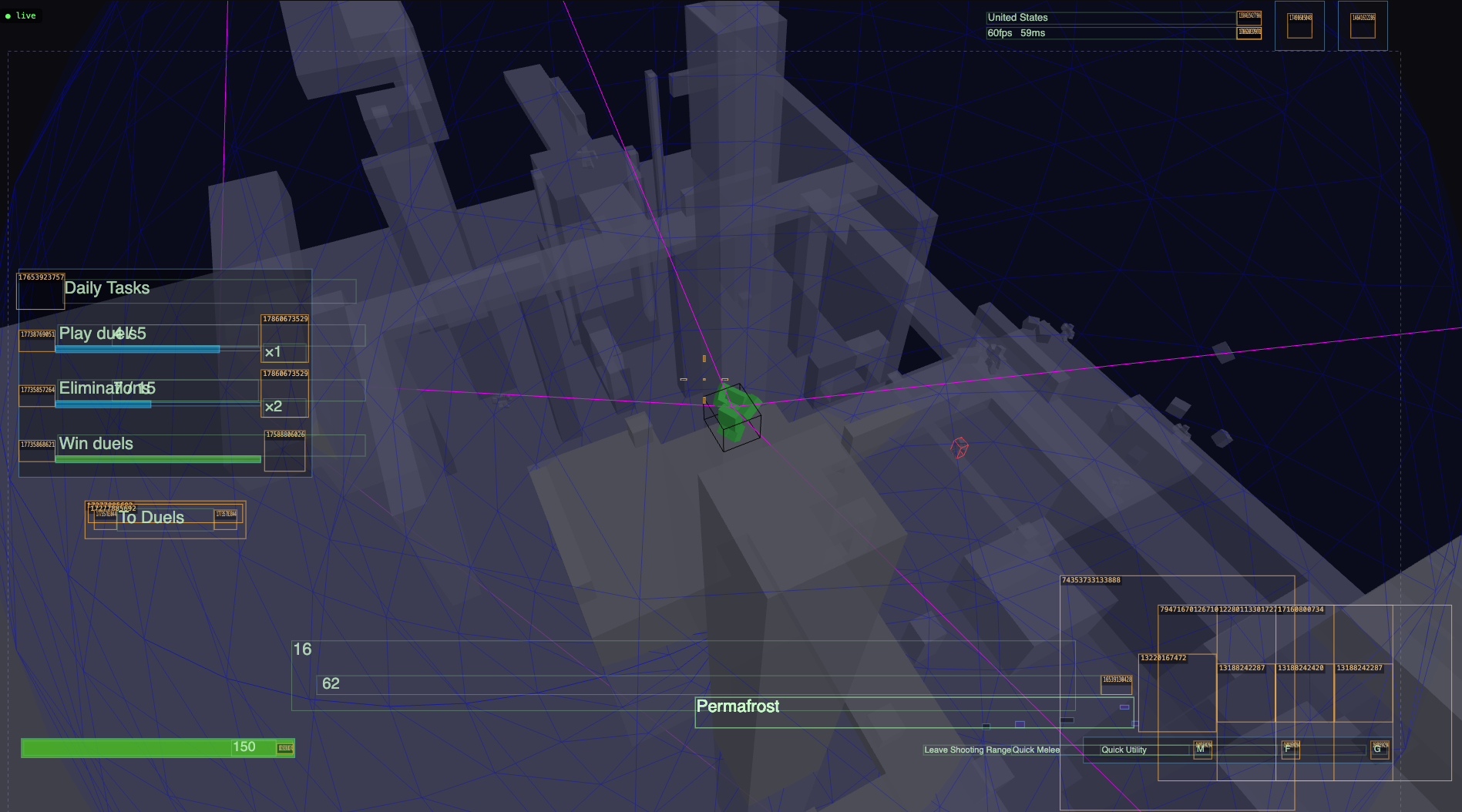}
  \caption{Bounding boxes extracted from the recorded scene graph, rendered
    from the player's camera: world geometry (gray), the player's body
    (green, with no separate body input), and UI elements with their text (outlined).}
  \label{fig:bounding_boxes}
\end{figure}

We store each session in a set of relational tables indexed by frame number
(\cref{fig:schema}). The instance table lists each object and its type
$c(v)$, while the add/remove table records $V^{+}_t$ and $V^{-}_t$. For each
property type, we store the changed values $P_t$ in a separate table keyed by
object, property name, and frame. The frame table records $\tau_t$. For each
input device, we record the events in $a_{u,t}$ in a table keyed by user and
frame. We join this table to the player's object $v_u$ using its user ID
property.
\Cref{fig:bounding_boxes} shows the bounding boxes we extract from the
recorded scene graph.

\section{Model Details}
\label{sec:appendix_model}

\subsection{Features}

\Cref{tab:model_features} lists the input features for each entity type. To
represent the world geometry, we select up to 2048 parts in the view frustum
with a far plane at 2048 studs, starting with the nearest. For the UI we use
up to 86 images, 72 text elements, and 35 frames. We represent up to 512 visual effects,
including those on player $u$. We distinguish 11 types of effects: Highlights,
ForceFields, ParticleEmitters, Beams, Trails, Fire, Smoke, Sparkles, and
point, spot, and surface lights.

Given an object pose $(R, x)$ and a camera pose $(R_c, x_c)$ in world
coordinates, we express the object's orientation and position relative to
the camera as $R_c^\top R$ and $R_c^\top(x - x_c)$, respectively. Rotating
or translating the world and camera together leaves both unchanged.

We use the same length scales across games, namely $\rho = 2048$
studs for world geometry and $\rho = 500$ studs for visual effects. To retain
resolution near the player without discarding distant entities, we map each
coordinate $z$ to $\operatorname{sign}(z)\log(1+|z|)/\log(1+\rho)$, clipped to $[-1,1]$, and
distances and sizes $r$ to $\log(1+r)/\log(1+\rho)$, clipped to $[0, 1]$.

We build each vocabulary from the recordings in that run's training subset.
UI images and text templates, meshes, base textures, and material variants
must occur in at least 32 recordings. For effect textures we require two
recordings in a 5\% sample. Within each vocabulary we retain the most
frequent eligible entries until they cover 99\% of occurrences or we run
out of eligible entries. Other entries map to an unknown token. Materials
have fixed IDs. We remove user IDs from avatar thumbnail URLs, collapse runs
of digits before lookup and parse up to two numbers per text, representing
each as $\operatorname{sign}(v)\log(1+|v|)$ with a validity bit.

\begin{table}[h]
  \caption{Per-entity inputs. Widths are MLP input dimensions. We sum the
    geometry and attribute MLP outputs for each part before normalization.
    Class and shape include an ``unknown'' category.}
  \label{tab:model_features}
  \begin{center}
    \begin{small}
      \begin{tabular}{llp{0.58\linewidth}r}
        \toprule
        Type & Capacity & Features (dimensions) & Width \\
        \midrule
        World geometry $\mathcal{W}$ & 2048 & position (3), log distance
          (1), orientation (9), log size (3); class (16) and shape (6),
          one-hot; query membership (2) & 40 \\
        Part attributes & same parts & color (3), reflectance (1);
          known, mesh present, texture present, owned by self, owned by
          another player (5); material, mesh, texture, and material variant
          embeddings ($4 \times 32$) & 137 \\
        UI images $\mathcal{I}$ & 86 & rectangle (4), color (4), rotation as
          $(\sin,\cos,\mathrm{known})$ (3); image embedding (64); owner label
          $o\,E_\ell$ (256), $o$ (1) & 332 \\
        UI texts $\mathcal{I}$ & 72 & rectangle (4), color (4), text size (1),
          rotation (3); template embedding (64), font embedding (8); parsed
          numbers (4) & 88 \\
        UI frames $\mathcal{I}$ & 35 & background color (3), rectangle (4),
          stroke flag and color (4), background transparency (1), rotation
          (3) & 15 \\
        Visual effects $\mathcal{F}$ & 512 & target position (3), log distance
          (1), log size (3); fill and outline color and transparency (8),
          zeroed unless the appearance is known; enabled (1), appearance known
          (1); type (11) and depth mode (3), one-hot; type-specific
          properties such as colors, rates, lifetimes, directions, and
          endpoints (35); texture embedding (32) & 98 \\
        Context $c$ & 1 & field of view (2); pointer mode (2); free cursor
          (3); viewport size (2) & 9 \\
        \bottomrule
      \end{tabular}
    \end{small}
  \end{center}
\end{table}

\subsection{Identity Labels}

\begin{figure}[h]
  \centering
  \begin{tikzpicture}[mfig, ui image/.style={inp, minimum width=22mm},
    player label/.style={minimum width=11mm}]
  \foreach \seq/\example in {1/17,2/92} {
    \begin{scope}[xshift={(\seq-1)*4.15cm}]
      \node at (0.85,2.65) {\textbf{Sequence \seq}};
      \node at (0,2.22) {UI image};
      \node at (2.25,2.22) {Label};
      \node[ui image] (portrait) at (0,1.75) {A's portrait};
      \node[ui image] (rank) at (0,1.05) {A on leaderboard};
      \node[ui image] (own) at (0,0.35) {$u$'s portrait};
      \node[ui image] (icon) at (0,-0.35) {Menu icon};
      \node[op,player label] (other) at (2.25,1.40) {\example};
      \node[selfbox,player label] (self) at (2.25,0.35) {\textsc{self}};
      \node[tensor,player label] (none) at (2.25,-0.35) {None};
      \draw[flow] (portrait.east) -- (other.west);
      \draw[flow] (rank.east) -- (other.west);
      \draw[flow] (own.east) -- (self.west);
      \draw[flow] (icon.east) -- (none.west);
    \end{scope}
  }
\end{tikzpicture}
  \caption{Sequence-relative identity. Player A's portrait and leaderboard
    image share a label, here 17 in one sequence and 92 in another.
    The controlled player $u$ always receives the label \textsc{self}.
    Images with no identified player receive no label.}
  \label{fig:identity}
\end{figure}
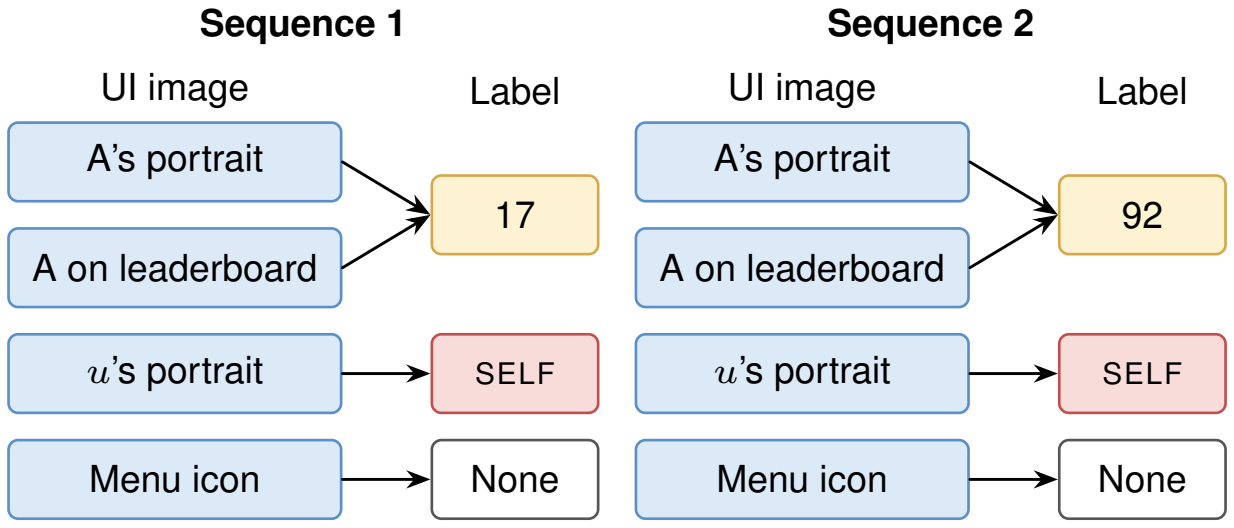

The same player can appear in multiple UI images, such as an avatar
portrait and a leaderboard thumbnail. In a sample
of the dataset, we found that no UI images depicted a player in several
games, compared with 80--100\% in games that make extensive use of
leaderboards. For each training sequence we draw a random
permutation $\pi$ of $L = 256$ labels, using the source file, start row,
and epoch as the seed (\cref{fig:identity,alg:labels}). At inference we
draw a permutation when initializing the model context. Within a sequence,
distinct players other than $u$ receive distinct labels until we exhaust
the $L$ labels, after which we reuse them cyclically. We reserve a separate
label for $u$. For each UI image we concatenate $(o\,E_\ell, o)$ to the
MLP input, where $E \in \mathbb{R}^{(L+1)\times 256}$ and $o$ indicates
whether the image has an identified player. World geometry uses only the
ownership flags in \cref{tab:model_features}.

\begin{algorithm}[h]
  \caption{Sequence-relative identity labels for one training sequence.}
  \label{alg:labels}
  \begin{algorithmic}
    \STATE {\bfseries Input:} player identifiers $g_{i,k}$ in UI image slots;
      the identifier $g^{\mathrm{self}}_i$ of player
      $u$; seed (file, start row, epoch)
    \STATE $\pi \leftarrow$ uniform random permutation of $\{0, \dots, L-1\}$ drawn from the seed
    \STATE $\mathrm{rank} \leftarrow$ empty map, $r \leftarrow 0$
    \FOR{UI image slots $(i,k)$ in time order, breaking ties by slot index}
      \STATE $o_{i,k} \leftarrow 1$
      \IF{$g_{i,k} = 0$ or slot $(i, k)$ is masked}
        \STATE $\ell_{i,k} \leftarrow 0$, $o_{i,k} \leftarrow 0$
      \ELSIF{$g_{i,k} = g^{\mathrm{self}}_i$}
        \STATE $\ell_{i,k} \leftarrow \textsc{self}$
      \ELSE
        \IF{$g_{i,k}$ has no rank}
          \STATE $\mathrm{rank}[g_{i,k}] \leftarrow r$, $r \leftarrow r + 1$
        \ENDIF
        \STATE $\ell_{i,k} \leftarrow \pi(\mathrm{rank}[g_{i,k}] \bmod L)$
      \ENDIF
    \ENDFOR
  \end{algorithmic}
\end{algorithm}

\begin{proposition}[Label exchangeability]
  \label{prop:labels}
  Let $\tau$ be a permutation of the labels $\{0, \dots, L-1\}$, extended to fix
  \textup{\textsc{self}} and to act on every label in a history $h$. If $\pi$ is
  uniform and independent of the data, the Bayes-optimal policy under the
  log-loss satisfies $\pi^\star(a \mid \tau h) = \pi^\star(a \mid h)$ for every
  $\tau$ and almost every history $h$.
\end{proposition}

\begin{proof}
  A history is $h = F(\xi, \pi)$, where $\xi$ is the label-free data and $F$
  replaces each rank $r$ by $\pi(r \bmod L)$, while the action $a$ is a function
  of $\xi$ alone. Then $\tau h = F(\xi, \tau \circ \pi)$, and $\tau\circ\pi$ is
  again uniform and independent of $\xi$, so $(\xi, \tau\circ\pi)$ and
  $(\xi, \pi)$ have the same law, hence so do $(\tau h, a)$ and $(h, a)$. For
  any measurable action set $A$ and history set $C$,
  $\Pr(a \in A, h \in C) = \Pr(a \in A, \tau h \in \tau C) =
  \Pr(a \in A, h \in \tau C)$, so $p(a \mid h) = p(a \mid \tau h)$ almost surely, and the
  log-loss minimizer is $\pi^\star(a \mid h) = p(a \mid h)$.
\end{proof}

\subsection{Game-State Tokenizer}

\begin{figure*}[t]
  \centering
  \begin{tikzpicture}[mfig]
  \def\cx{2.90}
  \def\bus{4.55}
  \draw[zoom] (0.10,1.38) rectangle (4.78,7.80);
  \node[ztitle] at (0.10,7.82) {Perceiver block $\times 4$};

  \node[inp, minimum width=22mm] (ctx) at (1.25,0.25) {Global context $c$};
  \node[op, minimum width=10mm] (gstem) at (3.65,0.25) {MLP};
  \draw[flow] (ctx) -- (gstem);
  \node[learn, minimum width=28mm] (init) at (\cx,0.98) {$Z^{(0)} = Z_0 + W_0\,g$};

  \foreach \name/\label/\yy in {ca/Typed cross-attention/1.98, sa/Self-attention/4.08, ff/SwiGLU/6.18} {
    \node[op, minimum width=26mm, minimum height=4.0mm] (\name-n) at (\cx,\yy) {AdaRMSNorm};
    \node[op, minimum width=26mm, minimum height=4.8mm] (\name-f) at (\cx,\yy+0.64) {\label};
    \node[sumnode] (\name-s) at (\cx,\yy+1.28) {+};
    \draw[flow] (\name-n) -- (\name-f);
    \draw[flow] (\name-f) -- node[right, text=condcolor, pos=0.45, inner sep=1.5pt] {\tiny$\times\gamma$} (\name-s);
    \coordinate (\name-in) at (\cx,\yy-0.44);
    \draw[flow] (\name-in) -- (\name-n);
    \draw[flow] (\name-in) -- (0.55,\yy-0.44) |- (\name-s);
  }
  \draw[line width=1.0pt, draw=opdraw, rounded corners=1.8pt] (ca-f.south west) rectangle (ca-f.north east);
  \draw[flow] (init.north) -- (ca-in);
  \draw[line width=0.55pt] (ca-s) -- (sa-in);
  \draw[line width=0.55pt] (sa-s) -- (ff-in);

  \draw[cond, -] (gstem.east) -- (\bus,0.25) -- (\bus,6.18);
  \node[text=condcolor, anchor=north west, inner sep=1pt] at (\bus+0.02,0.62) {\tiny $g$};
  \draw[cond] (\bus,0.98) -- (init.east);
  \foreach \name in {ca,sa,ff} {
    \draw[cond] (\bus,0 |- \name-n.east) -- (\name-n.east);
  }

  \node[op, minimum width=24mm, line width=1.0pt] (ro) at (\cx,8.51) {Readout};
  \draw[flow] (ff-s) -- (ro);
  \node[op, minimum width=24mm] (pol) at (\cx,9.33) {Policy};
  \draw[flow] (ro) -- node[right, pos=0.5, inner sep=1.5pt] {\tiny $e^1_i, e^2_i$} (pol);

  \draw[zoom] (5.36,6.75) rectangle (17.02,9.60);
  \node[ztitle, anchor=north west] at (5.42,9.57) {Readout at policy width};
  \node[learn] (q0) at (6.40,8.35) {$Q_0\in\mathbb{R}^{2\times2048}$};
  \node[op, minimum width=11mm] (qn) at (8.55,8.35) {RMSNorm};
  \node[op, minimum width=15mm] (rca) at (10.25,8.35) {Cross-attn};
  \node[tensor] (zl) at (7.35,7.35) {$Z^{(4)}\in\mathbb{R}^{16\times256}$};
  \node[op, minimum width=11mm] (kvn) at (10.25,7.35) {RMSNorm};
  \node[sumnode] (rs1) at (11.55,8.35) {+};
  \node[op, minimum width=20mm] (rff) at (13.25,8.35) {RMSNorm, SwiGLU};
  \node[sumnode] (rs2) at (14.85,8.35) {+};
  \node[outp, minimum width=12mm] (st) at (16.05,8.35) {$e^1_i, e^2_i$};
  \draw[flow] (q0) -- (qn);
  \draw[flow] (qn) -- (rca);
  \draw[flow] (zl) -- (kvn);
  \draw[flow] (kvn) -- node[right, pos=0.45, inner sep=1pt] {\tiny K, V} (rca);
  \draw[flow] (rca) -- (rs1);
  \draw[flow] (rs1) -- (rff);
  \draw[flow] (rff) -- (rs2);
  \draw[flow] (rs2) -- (st);
  \draw[flow] (7.75,8.35) -- (7.75,8.85) -| (rs1);
  \draw[flow] (11.95,8.35) -- (11.95,8.85) -| (rs2);

  \draw[zoom] (5.36,-0.15) rectangle (17.02,6.40);
  \node[ztitle, anchor=north west] at (5.42,6.37) {Typed cross-attention: one gated residual sublayer per type, applied in order};
  \node[note, anchor=north west] at (5.42,6.00)
    {$Z \leftarrow Z + \gamma_m \odot \text{CrossAttn}_m\big(\text{AdaRMSNorm}_m(Z),\ E_m\big)$\quad for $m = $ UI, effects, world};
  \node[nulltok] at (15.42,5.88) {};
  \node[note, anchor=west] at (15.60,5.88) {null token};
  \draw[flow, line width=0.7pt] (5.62,5.35) node[left, inner sep=1pt] {$Z$} -- (16.62,5.35) node[right, inner sep=1pt] {$Z'$};

  \foreach \m/\xx/\title in {ui/7.40/UI elements, vfx/11.10/Visual effects,
                              obj/14.80/World geometry} {
    \node[op, minimum width=17mm, minimum height=5.2mm] (\m-ca) at (\xx,4.45) {Cross-attn};
    \draw[flow] (\xx-0.50,5.35) -- node[left, pos=0.5, inner sep=0.8pt] {\tiny Q} (\xx-0.50,4.71);
    \node[sumnode] (\m-s) at (\xx+0.50,5.35) {+};
    \draw[flow] (\xx+0.50,4.71) -- node[right, pos=0.45, text=condcolor, inner sep=0.8pt] {\tiny$\times\gamma_m$} (\m-s);
    \node[nulltok] (\m-t0) at (\xx-0.64,3.50) {};
    \node[tok] (\m-t1) at (\xx-0.32,3.50) {};
    \node[tok] (\m-t2) at (\xx+0.00,3.50) {};
    \node[tok] (\m-t3) at (\xx+0.32,3.50) {};
    \node[inner sep=0pt] at (\xx+0.64,3.50) {\tiny$\cdots$};
    \draw[flow] (\xx,3.70) -- node[right, pos=0.4, inner sep=0.8pt] {\tiny K, V} (\m-ca.south);
    \node[op, minimum width=16mm, minimum height=4.4mm] (\m-norm) at (\xx,2.72) {RMSNorm};
    \draw[flow] (\m-norm) -- (\xx,3.30);
    \node[op, minimum width=16mm, minimum height=4.4mm] (\m-mlp) at (\xx,1.88) {MLP};
    \draw[flow] (\m-mlp) -- (\m-norm);
    \node[inp, minimum width=18.5mm, minimum height=6.0mm] (\m-in) at (\xx,0.80) {\title};
    \draw[flow] (\m-in) -- (\m-mlp);
  }

  \draw[zoomlink] (ca-f.north east) -- (5.36,6.40);
  \draw[zoomlink] (ca-f.south east) -- (5.36,-0.15);
  \draw[zoomlink] (ro.north east) -- (5.36,9.60);
  \draw[zoomlink] (ro.south east) -- (5.36,6.75);
\end{tikzpicture}
  \caption{Architecture of the game-state tokenizer. \emph{Left:} We
    initialize 16 latents from the global context $c$ and refine them with
    four Perceiver blocks. AdaRMSNorm applies RMSNorm followed by the
    modulation $(1+\alpha)\odot\cdot+\beta$. A gate $\gamma$ scales the
    output of each sublayer. We predict all three parameters from $g$ and
    initialize them to zero (adaLN-Zero, \cref{eq:adaln}). For each inference
    interval, the readout maps the latents to the two state tokens used by
    the policy (\cref{fig:policy}). \emph{Bottom right:} Each stream
    has its own MLPs, RMSNorm, projections, softmax, and learned null token.
    Each stream updates the latents in turn. \emph{Top right:} The readout
    operates at the width of the policy.}
  \label{fig:architecture}
\end{figure*}
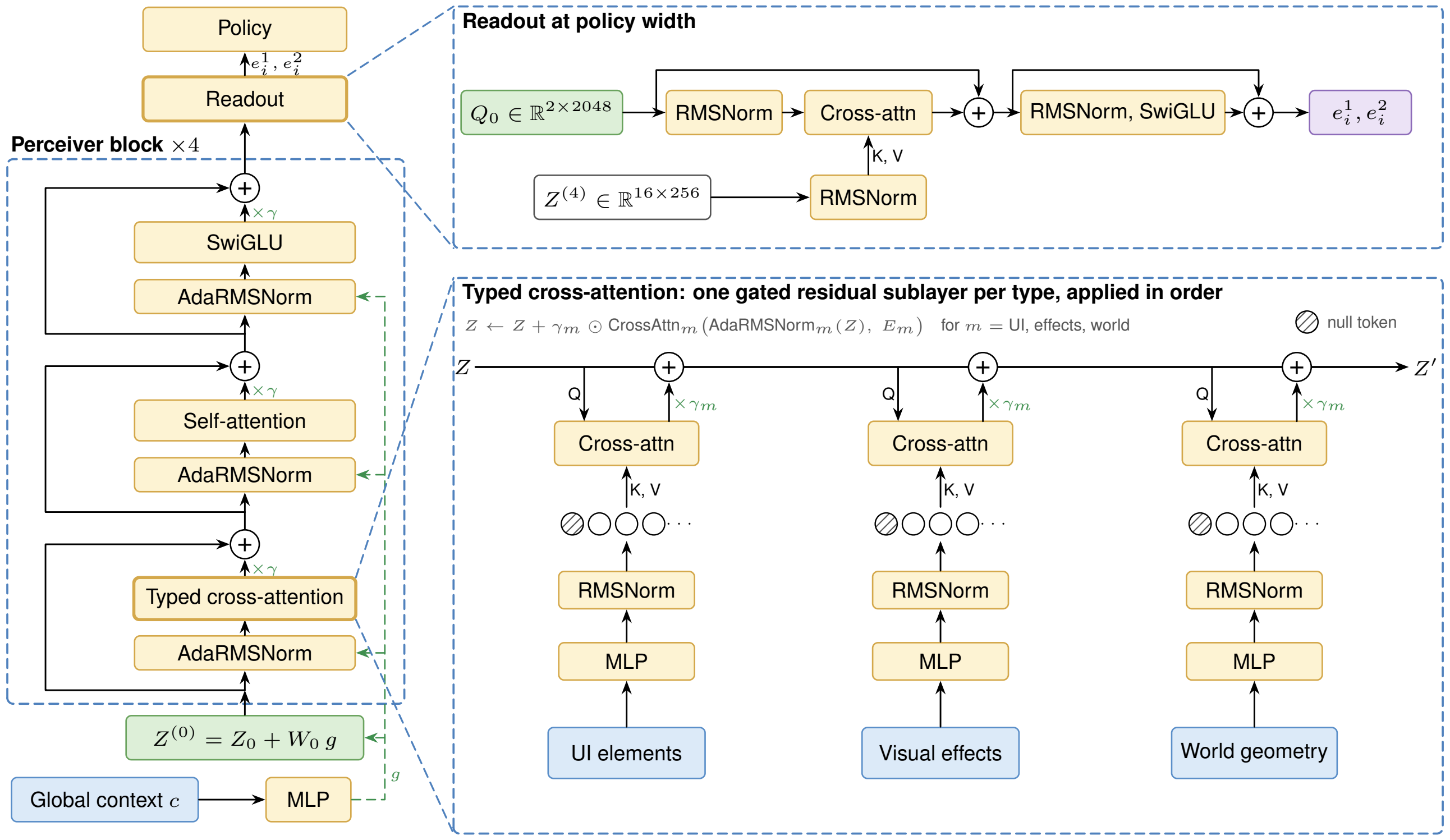

For each entity type we use a two-layer MLP with GELU activation, no biases,
and a hidden layer of width $\max(256, 64\lceil 2 d_{\mathrm{in}}/64\rceil)$,
followed by RMSNorm with a learned scale~\cite{zhang2019rmsnorm}. We zero
and mask padded entities. For visual effects we instead use a separate
hidden layer of width 64 for each effect type so that each type trains only
its own weights.
We use separate MLPs and learned type embeddings for images, texts, and
frames before combining them into a single UI set. We prepend a null token
to each set. This ensures that cross-attention is well defined even when
the corresponding entity type is absent from the frame and allows the
latents to attend to ``nothing''. The resulting key--value sets are
$E_m \in \mathbb{R}^{(N_m+1)\times 256}$.

We embed the global context as $g = \mathrm{MLP}(c)$ and initialize the
latents as $Z^{(0)} = Z_0 + \mathrm{reshape}(W_0\, g)$ with learned $Z_0$.
We condition each residual sublayer $f$ on $g$ using
adaLN-Zero~\citep{peebles2023dit}:
\begin{equation}
  Z \leftarrow Z + \gamma_f \odot f\left(\mathrm{n}(Z)\odot(1+\alpha_f)+\beta_f\right),
  \label{eq:adaln}
\end{equation}
where $(\alpha_f,\beta_f,\gamma_f) = W_f\, g$ and $\mathrm{n}$ is RMSNorm
without learned parameters. We call the operation
$\mathrm{n}(Z)\odot(1+\alpha_f)+\beta_f$ AdaRMSNorm.
At initialization each $W_f$ is zero, so each block implements the
identity mapping and the latents encode only $c$. However, as
$\partial Z / \partial \gamma_f = f(\cdot) \neq 0$, the gates receive gradients
from the first training step.

For each stream we use cross-attention with 8 query heads and a single
shared key--value head~\cite{shazeer2019mqa}. We RMS-normalize the queries
and keys per head throughout the tokenizer. Sharing keeps the cost of keys and
values low even for 2048 parts. On GPUs we implement cross-attention as a
Triton kernel that folds the query heads into the query axis and reads the
keys and values of each frame once.{}

The readout attends to the latents $Z^{(4)}$ from the fourth Perceiver
block. We use two learned queries $Q_0 \in \mathbb{R}^{2 \times 2048}$
and cross-attention with 8 heads. We project the keys and values from 256
to 2048 dimensions and follow cross-attention with a SwiGLU
layer~\cite{shazeer2020glu}. Both layers use pre-normalization and residual
connections:
\begin{equation}
  E' = Q_0 + \mathrm{Attn}\big(\mathrm{RMS}(Q_0),\, \mathrm{RMS}(Z^{(4)})\big),
  \qquad
  (e^1_i, e^2_i) = E' + \mathrm{SwiGLU}\big(\mathrm{RMS}(E')\big).
  \label{eq:readout}
\end{equation}

\subsection{Temporal Transformer and Action Decoder}

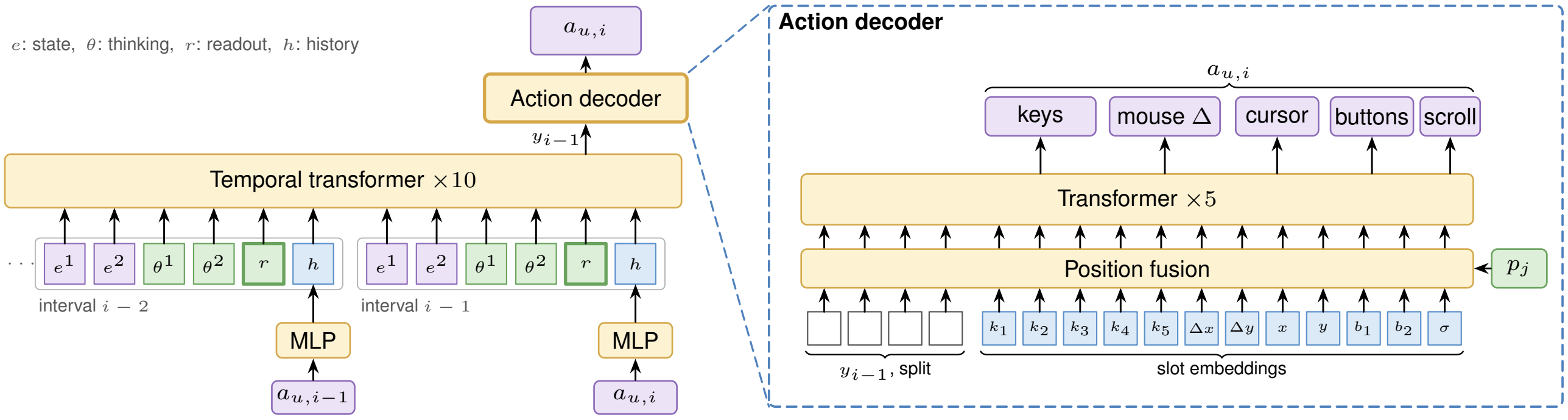
\begin{figure*}[t]
  \centering
  \begin{tikzpicture}[mfig]
  \tikzset{
    kS/.style={sq, minimum size=0.44cm, fill=outfill, draw=outdraw},
    kT/.style={sq, minimum size=0.44cm, fill=learnfill, draw=learndraw},
    kR/.style={sq, minimum size=0.44cm, fill=learnfill, draw=learndraw, line width=1.0pt},
    kH/.style={sq, minimum size=0.44cm, fill=infill, draw=indraw},
    kP/.style={sq, minimum size=0.36cm, fill=white, draw=inkgray},
    kA/.style={sq, minimum size=0.36cm, fill=infill, draw=indraw, font=\sffamily\tiny, inner sep=0pt}}

  \node[note, anchor=west] at (0.10,3.62) {$e$: state,\ \ $\theta$: thinking,\ \ $r$: readout,\ \ $h$: history};
  \node[note] at (0.30,1.25) {$\cdots$};
  \foreach \step/\xo/\lab/\act in {0/0.75/i-2/a_{u,i-1}, 1/4.25/i-1/a_{u,i}} {
    \draw[line width=0.35pt, draw=black!30, rounded corners=1.5pt]
      (\xo-0.32,0.97) rectangle (\xo+3.02,1.53);
    \node[note, anchor=north west] at (\xo-0.34,0.93) {interval $\lab$};
    \foreach \i/\kind/\name in {0/kS/e^1, 1/kS/e^2, 2/kT/\theta^1, 3/kT/\theta^2, 4/kR/r, 5/kH/h} {
      \pgfmathsetmacro{\xx}{\xo + \i*0.54}
      \node[\kind] at (\xx,1.25) {\tiny$\name$};
      \draw[flow] (\xx,1.47) -- (\xx,1.86);
    }
    \node[op, minimum width=8mm, minimum height=3.8mm, inner sep=1pt] (mlp\step) at (\xo+2.70,0.42) {MLP};
    \node[outp, minimum width=9mm, minimum height=3.6mm, inner sep=1pt] (act\step) at (\xo+2.70,-0.20) {$\act$};
    \draw[flow] (act\step) -- (mlp\step);
    \draw[flow] (mlp\step) -- (\xo+2.70,1.03);
  }
  \node[op, minimum width=73.5mm, minimum height=5.8mm] (trunk) at (3.775,2.15) {Temporal transformer $\times 10$};

  \node[op, minimum width=22mm, line width=1.0pt] (dec) at (6.41,3.05) {Action decoder};
  \node[outp, minimum width=12mm] (out) at (6.41,3.78) {$a_{u,i}$};
  \draw[flow] (6.41,2.44) -- node[left, pos=0.45, inner sep=1pt] {\tiny $y_{i-1}$} (dec);
  \draw[flow] (dec) -- (out);

  \draw[zoom] (8.40,-0.30) rectangle (17.02,4.05);
  \node[ztitle, anchor=north west] at (8.46,4.02) {Action decoder};
  \foreach \j in {0,...,3} {
    \pgfmathsetmacro{\xx}{9.00 + \j*0.44}
    \node[kP] at (\xx,0.55) {};
    \draw[flow] (\xx,0.73) -- (\xx,0.99);
    \draw[flow] (\xx,1.41) -- (\xx,1.68);
  }
  \foreach \j/\lab in {0/k_1, 1/k_2, 2/k_3, 3/k_4, 4/k_5, 5/\Delta x, 6/\Delta y, 7/x, 8/y, 9/b_1, 10/b_2, 11/\sigma} {
    \pgfmathsetmacro{\xx}{10.90 + \j*0.44}
    \node[kA] at (\xx,0.55) {\scalebox{0.85}{$\lab$}};
    \draw[flow] (\xx,0.73) -- (\xx,0.99);
    \draw[flow] (\xx,1.41) -- (\xx,1.68);
  }
  \draw[decorate, decoration={brace, amplitude=2pt, mirror}, line width=0.45pt]
    (8.80,0.30) -- (10.52,0.30) node[midway, below=1.5pt, font=\sffamily\tiny] {$y_{i-1}$, split};
  \draw[decorate, decoration={brace, amplitude=2pt, mirror}, line width=0.45pt]
    (10.70,0.30) -- (15.94,0.30) node[midway, below=1.5pt, font=\sffamily\tiny] {slot embeddings};
  \node[op, minimum width=73mm, minimum height=4.2mm] (fuse) at (12.40,1.20) {Position fusion};
  \node[learn, minimum width=6mm, minimum height=4.2mm, inner sep=1pt] (pos) at (16.55,1.20) {$p_j$};
  \draw[flow] (pos) -- (fuse);
  \node[op, minimum width=73mm, minimum height=5.5mm] (dtf) at (12.40,1.95) {Transformer $\times 5$};
  \foreach \hn/\xx/\ww/\lab in {keys/11.35/12/keys, rel/12.70/12/{mouse $\Delta$}, abs/13.92/9/cursor,
                                 btn/14.95/9/buttons, scr/15.80/6.5/scroll} {
    \node[outp, minimum width=\ww mm, minimum height=4.2mm, inner sep=1pt] (h-\hn) at (\xx,2.85) {\lab};
    \draw[flow] (\xx,2.23) -- (h-\hn);
  }
  \draw[decorate, decoration={brace, amplitude=2.5pt}, line width=0.45pt]
    (10.75,3.12) -- (16.05,3.12) node[midway, above=1.5pt] {$a_{u,i}$};

  \draw[zoomlink] (dec.north east) -- (8.40,4.05);
  \draw[zoomlink] (dec.south east) -- (8.40,-0.30);
\end{tikzpicture}
  \caption{Architecture of our policy, which follows open
    Pixels2Play~\cite{yue2026scaling}. \emph{Left:} Each interval contributes
    the state tokens $e^1, e^2$ (\cref{fig:architecture}), two learned thinking
    tokens $\theta$, a learned readout token $r$, and a history token $h$.
    At step $i-1$, the history MLP embeds $a_{u,i}$ for later steps.
    No other token attends to a readout token, and the readout
    token cannot attend to the history token of the same interval
    (\cref{fig:policy_mask}). \emph{Right:} The action decoder takes the
    readout output $y_{i-1}$ as eight prefix tokens that attend to
    each other and predicts the 12 slots of $a_{u,i}$ autoregressively.
    We fuse each token
    with its learned position $p_j$ on the RMS sphere and use no rotary
    embedding in the attention layers.}
  \label{fig:policy}
\end{figure*}

\begin{figure}[h]
  \centering
  \begin{tikzpicture}[mfig]
  \def\cs{0.31}
  \def\gx{0.75}
  \def\gy{3.55}
  \foreach \q in {0,...,11} {
    \foreach \k in {0,...,11} {
      \pgfmathtruncatemacro{\qs}{int(\q/6)}
      \pgfmathtruncatemacro{\ks}{int(\k/6)}
      \pgfmathtruncatemacro{\qt}{mod(\q,6)}
      \pgfmathtruncatemacro{\kt}{mod(\k,6)}
      \pgfmathtruncatemacro{\ok}{
        (\ks < \qs) * (\kt != 4)
        + (\ks == \qs) * ( (\qt < 4) * (\kt < 4) + (\qt == 4) * (\kt < 5) + (\qt == 5) * (\kt != 4) )}
      \ifnum\ok>0
        \fill[zoomdraw!70] (\gx+\k*\cs,\gy-\q*\cs) rectangle ++(\cs,-\cs);
      \fi
      \draw[line width=0.2pt, draw=black!25] (\gx+\k*\cs,\gy-\q*\cs) rectangle ++(\cs,-\cs);
    }
  }
  \draw[line width=0.5pt] (\gx,\gy) rectangle ++(12*\cs,-12*\cs);
  \draw[line width=0.5pt] (\gx+6*\cs,\gy) -- ++(0,-12*\cs);
  \draw[line width=0.5pt] (\gx,\gy-6*\cs) -- ++(12*\cs,0);
  \foreach \i/\n in {0/e^1,1/e^2,2/\theta^1,3/\theta^2,4/r,5/h,6/e^1,7/e^2,8/\theta^1,9/\theta^2,10/r,11/h} {
    \node[font=\sffamily\tiny, inner sep=0pt] at (\gx+\i*\cs+0.5*\cs,\gy+0.15) {$\n$};
    \node[font=\sffamily\tiny, inner sep=0pt, anchor=east] at (\gx-0.06,\gy-\i*\cs-0.5*\cs) {$\n$};
  }
  \node[note] at (\gx+3*\cs,\gy+0.40) {interval $i-2$};
  \node[note] at (\gx+9*\cs,\gy+0.40) {interval $i-1$};
  \node[note, anchor=west, align=left] at (\gx+12*\cs+0.25,\gy-6*\cs)
    {rows: queries\\[-1pt]columns: keys\\[-1pt]filled: attended};
\end{tikzpicture}
  \caption{Attention mask of the temporal transformer over two intervals
    (\cref{fig:policy}). Within an interval, state and thinking tokens attend
    to each other, the readout token $r$ attends to them and to itself, and the
    history token $h$ attends to all of them except $r$.
    Every token attends to all earlier tokens except readout tokens.}
  \label{fig:policy_mask}
\end{figure}
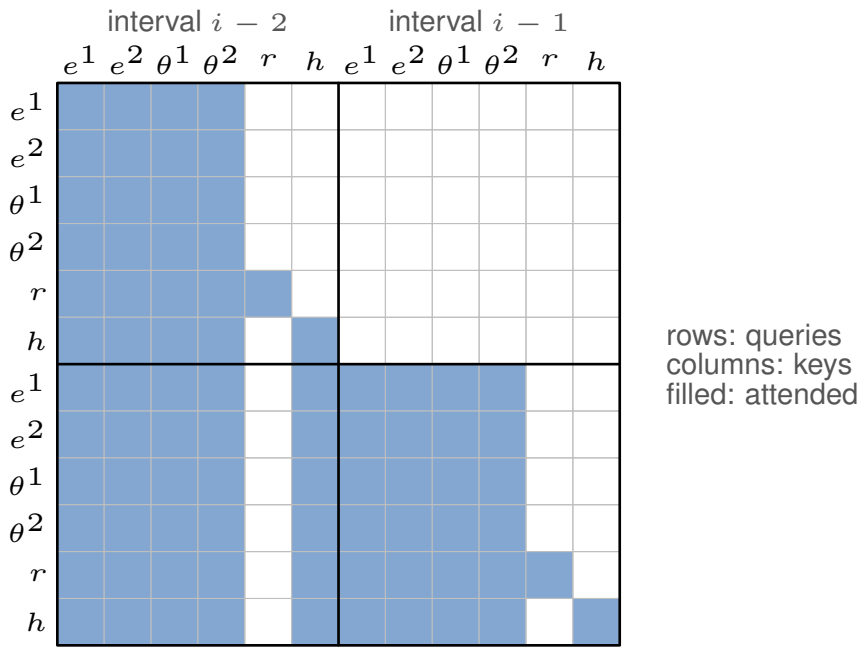

For the interval with state $s_{u,i-1}$ we use the state tokens
$e^1_{i-1}, e^2_{i-1}$, two thinking tokens, a readout token $r_{i-1}$, and a
history token $h_{i-1}$ (\cref{fig:policy}). The readout predicts the action
$a_{u,i}$. To obtain $h_{i-1}$ we apply a two-layer MLP to the 12 slot
embeddings of this action. During training, $h_{i-1}$ encodes the recorded
target $a_{u,i}$. The readout $r_{i-1}$ can attend to $h_{i-2}$, which
encodes $a_{u,i-1}$, but not to $h_{i-1}$, so it cannot see its own target
(\cref{fig:policy_mask}). At inference we first use the sampled action
and later correct the cached history using the client's reports
(\cref{sec:appendix_inference}). We use the attention mask of open
Pixels2Play~\cite{yue2026scaling}. Its predecessor masked past actions to
avoid copying them~\cite{yue2025pixels2play, dehaan2019causal}. In contrast,
open Pixels2Play conditions on past actions using one token per action
component, whereas we use a single history token per interval. As we pack
several recording segments into each training sequence, we also mask
attention across segment boundaries. In the transformer we use
pre-norm RMSNorm, QK-norm~\cite{henry2020qknorm}, rotary position
embeddings~\cite{su2024roformer} over token positions, dense SwiGLU feed-forward
layers, and dropout of 0.1 on the attention output. We implement attention
with FlexAttention~\cite{dong2024flexattention}. At inference we use a
rolling key--value (KV) cache with a 600-step attention window.

The 12 categorical slots encode five keys, two axes of relative mouse
movement, two axes of absolute cursor position, two mouse buttons, and
scroll. For an interval of $K=6$ subactions, we encode a key $k$ held
during subactions $J \subseteq \{0, \dots, K-1\}$ as a single token
\begin{equation}
  \kappa(k, J) = k \cdot 2^{K} + \textstyle\sum_{j \in J} 2^{j},
  \label{eq:composition}
\end{equation}
so that each key slot has $48 \cdot 2^6 = 3{,}072$ classes (47 keys and
``none''). We assign the five key slots to the keys held longest, breaking
ties by encoding order. Opposite movement keys pressed in the same subaction
cancel. We use the same encoding for the two mouse-button slots
($4 \cdot 2^6 = 256$ classes).

We sum the relative mouse movement over the
interval and discretize the result into 31 horizontal and 29 vertical bins,
with the finest resolution near zero. We discretize the absolute cursor
position into 256 uniform bins per viewport axis and the scroll into 15
bins. The game controls the pointer mode: relative movement applies when
the cursor is locked and absolute position when it is free. We use reserved
input tokens for the inactive pair and supervise neither pair if the mode
is unknown. At inference, we distribute the predicted relative movement
evenly across the six subactions when the cursor is locked. When it is
free, we repeat the predicted absolute position in each subaction. In
both modes, we apply the entire scroll increment in the first subaction.

To avoid discarding state information through a projection, we split
$y_{i-1}$ into eight prefix tokens of width 256 and append the 12 slot
embeddings. Attention is bidirectional within the prefix and causal for the
slots. We predict slot $j$ from the position that has seen the prefix and
all slots preceding $j$. For each token we fuse a value embedding $v$ with
a learned position embedding $p$ on the unit-RMS sphere,
$x = \hat\sigma\big(\hat v + \lambda \odot (\hat\sigma(\mathrm{SwiGLU}([\hat v;
\hat p])) - \hat v)\big)$, with $\hat\sigma(z) = z / \mathrm{RMS}(z)$,
$\hat v = \hat\sigma(v)$, $\hat p = \hat\sigma(p)$, and a learned per-channel
$\lambda \in (0, 0.9)$, in the spirit of nGPT~\cite{loshchilov2025ngpt}.
The decoder uses these fused positions instead of rotary embeddings.
We use the same embedding tables for teacher forcing, sampling, and the
history token.

\subsection{Training}

For each component $c$ (keys, horizontal pointer, vertical pointer, mouse
buttons, or scroll), let $I_c$ index its supervised slots. Slot $j$ has
cross-entropy $\ell_j$, class set $\mathcal{C}_j$, and softmax partition
function $Z_j$. We normalize each supervised slot's cross-entropy by the
logarithm of its class count. The normalized imitation loss is
\begin{equation}
  \mathcal{L} = \sum_{c:\,|I_c|>0}\frac{1}{|I_c|}
    \sum_{j\in I_c}\left(\frac{\ell_j}{\log|\mathcal{C}_j|}
    + \lambda_z(\log Z_j)^2\right),
  \label{eq:loss}
\end{equation}
with z-loss weight $\lambda_z = 10^{-4}$~\cite{chowdhery2023palm}.
A uniform predictor contributes 1 to the cross-entropy term per nonempty
component. For each pointer axis, the two heads have different class counts.
We normalize them separately and weight their means by their numbers of
supervised slots. For optimization we use AdamW~\cite{loshchilov2019adamw}
with cosine learning-rate decay and gradient clipping. We apply weight decay
only to linear weights and use bf16 computation with fp32 parameters
(\cref{tab:hparams}). We do not use data augmentation.

\section{Inference Protocol Details}
\label{sec:appendix_inference}

\subsection{Client and Server Implementation}

The first client timestamp anchors the 60\,Hz grid (\cref{sec:inference}).
Both sides use client timestamps, so their clocks need not be synchronized.
A frame exactly halfway between two scheduled timestamps belongs to the
later slot. We omit the player index $u$ below.

\paragraph{Client.}
The client buffers at most one predicted subaction per grid slot. After
a dropped frame, it combines the missed subactions with the current one.
It sums relative mouse movement and scroll but uses only the latest key
states, mouse button states, and absolute cursor position. For example,
if a missed subaction presses a key and the next subaction releases it,
the game never registers the key press.
If no new subaction is available for the current frame, the client maintains
the previous key and mouse button states without moving the mouse or scrolling.
On each frame, the client sends the server an update containing the game
state and the inputs it actually applied.

\begin{figure}[htbp]
  \centering
  \resizebox{\linewidth}{!}{%
\begin{tikzpicture}[mfig, x=10.5mm, font=\sffamily\small]
  \tikzset{
    lane/.style={anchor=east, text=inkgray},
    case label/.style={anchor=west, align=left, font=\sffamily\small\bfseries},
  }
  \node[lane] at (-0.6,1.61) {Client time (ms)};
  \foreach \j/\t in {0/100,1/117,2/133,3/150,4/167,5/183,
                     6/200,7/217,8/233,9/250,10/267,11/283} {
    \node at (\j,1.61) {\t};
    \draw[black!20] (\j,1.38) -- (\j,1.27);
  }
  \foreach \i/\x in {1/2.5,2/8.5} {
    \node[font=\sffamily\small\bfseries] at (\x,2.10) {Interval \i};
    \draw[black!35] (\x-2.94,1.87) -- (\x+2.94,1.87);
  }
  \draw[black!35] (5.5,2.28) -- (5.5,-4.55);
  \foreach \y in {-0.47,-2.40} {
    \draw[black!20] (-4,\y) -- (11.5,\y);
  }
  \foreach \rowid/\start/\stateid/\chunkid/\col/\titletext in {
      0/0/1/2/chunktwo/{No frames\\dropped},
      1/1/1/2/chunktwo/{First frame\\dropped},
      2/6/2/3/chunkthree/{All six frames\\dropped}} {
    \begin{scope}[shift={(0,-1.93*\rowid)}]
      \node[case label] at (-4,0.43) {\titletext};
      \node[lane] at (-0.6,0.86) {Server};
      \node[lane] at (-0.6,0) {Client};
      \draw[black!40] (-0.45,0.86) -- (5.44,0.86);
      \draw[black!40] (-0.45,0) -- (11.44,0);
      \foreach \j in {0,...,5} {
        \ifnum\j<\start
          \node[missing frame] at (\j,0) {};
        \else
          \node[protocol frame] at (\j,0) {};
        \fi
        \ifnum\rowid<2
          \node[protocol input=chunktwo, minimum size=5mm] at (6+\j,0) {\j};
        \else
          \node[protocol frame] at (6+\j,0) {};
        \fi
      }
      \ifnum\rowid<2
        \node[text=chunktwo] at (8.5,0.55) {Apply $a_2$ starting at 200\,ms};
        \draw[buffered=chunktwo] (\start+3,0) -- (5.74,0);
        \node[text=chunktwo] at (4.35+0.45*\start,0.31) {Buffered};
      \else
        \node at (2.5,0.56) {No update, so no prediction of $a_2$};
        \node at (8.5,-0.35) {Hold previous inputs};
        \draw[black!40] (5.56,0.86) -- (11.44,0.86);
        \draw[buffered=chunkthree,->] (9,0) -- (11.45,0);
        \node[text=chunkthree] at (10.25,0.28) {Buffered};
      \fi
      \begin{scope}[shift={(\start,0)}]
        \draw[flow] (0,0.09) -- node[right=3pt] {$s_{\stateid}$} (0.38,0.80);
        \draw[\col,line width=2pt] (0.38,0.86) -- (2.62,0.86);
        \node[text=\col] at (1.5,1.14) {Predict $a_{\chunkid}$};
        \draw[flow,draw=\col] (2.62,0.80) -- node[left=3pt,text=\col] {$a_{\chunkid}$} (3,0.09);
      \end{scope}
    \end{scope}
  }
\end{tikzpicture}}
  \caption{The first available frame triggers inference. Solid dots mark
    client frames, dashed circles mark drops, and the black arrow identifies
    the update the server uses. With 50\,ms end-to-end latency, dropping the
    first frame delays receipt of $a_2$ from 150 to 167\,ms, but subaction
    $a_{2,0}$ is still due at 200\,ms. If all six frames are missing, the
    update at 200\,ms triggers prediction of $a_3$, not $a_2$.}
  \label{fig:inference_server}
\end{figure}
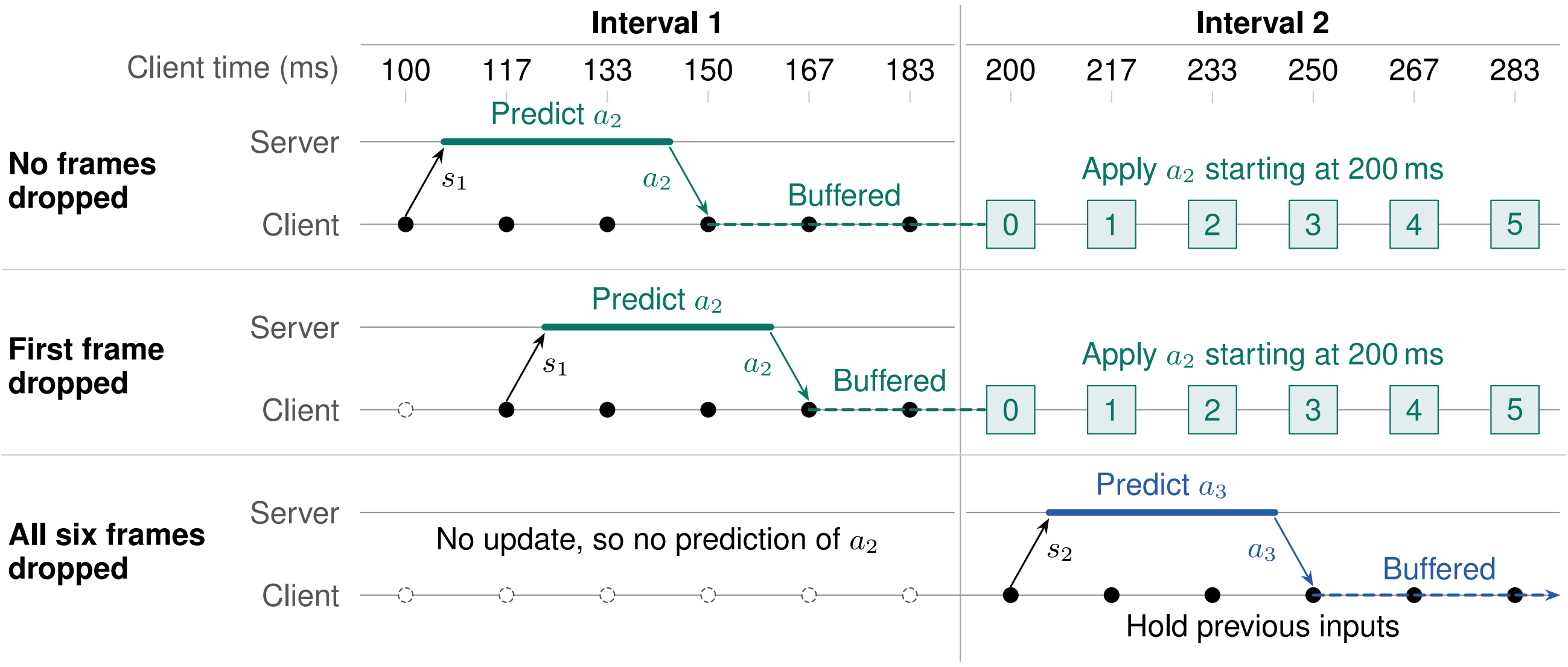

\paragraph{Inference server.}
The server takes $s_i$ from the first update in interval $i$. If none
arrives, it skips that step rather than predicting $a_{i+1}$ later
(\cref{fig:inference_server}). If an update waits more than 200\,ms and
newer updates are available, the server records the skipped updates and
advances to the newest one. It resets the model's context when clearing
such a backlog and at the start of each session.

\begin{figure}[htbp]
  \centering
  \resizebox{\linewidth}{!}{%
\begin{tikzpicture}[mfig, font=\sffamily\normalsize]
  \tikzset{
    key state/.style={protocol input=chunkone, minimum width=9.5mm, minimum height=5.5mm},
    step label/.style={anchor=west, align=left},
    prediction/.style={protocol input=#1, minimum width=22mm, minimum height=6.5mm},
  }
  \node[anchor=east,text=inkgray] at (-0.65,0.72) {Client time (ms)};
  \foreach \j/\t in {0/100,1/117,2/133,3/150,4/167,5/183} {
    \node at (1.08*\j,0.72) {\t};
    \node[key state] at (1.08*\j,0) {\ifnum\j<3 down\else up\fi};
    \ifnum\j<2
      \node[key state,fill=white,line width=1pt] at (1.08*\j,-1.85) {up};
      \draw[flow,draw=chunkone] (1.08*\j,-0.36) -- (1.08*\j,-1.49);
    \else
      \node[key state] at (1.08*\j,-1.85) {\ifnum\j=2 down\else up\fi};
    \fi
  }
  \node[step label] at (-3.45,0) {\textbf{100\,ms: predict}\\Planned $a_1$};
  \node[step label] at (-3.45,-1.85) {\textbf{200\,ms: replay}\\Applied $a_1$};
  \node[text=chunkone,anchor=west] at (2.32,-0.92) {Client receives $a_1$};
  \draw[flow,draw=chunkone] (2.16,-0.92) -- (2.16,-1.49);
  \foreach \y in {0,-1.85} {
    \node at (6.40,\y) {$+\,s_1$};
    \draw[flow] (6.93,\y) -- (7.55,\y);
  }
  \node[prediction=chunktwo] (sent) at (8.80,0) {Send $a_2$};
  \node at (8.80,-1.85) {Corrected\\KV cache};
  \node at (10.16,-1.85) {$+$};
  \node[prediction=chunktwo] (plan) at (11.72,-1.85) {Plan for $a_2$};
  \draw[flow,draw=chunktwo] (sent.east) -| (plan.north)
    node[pos=0.75,right,text=chunktwo] {Keep $a_2$};
  \node at (13.32,-1.85) {$+\,s_2$};
  \draw[flow] (13.80,-1.85) -- (14.26,-1.85);
  \node[prediction=chunkthree,anchor=west] at (14.32,-1.85) {Predict $a_3$};
\end{tikzpicture}}
  \caption{Correcting the KV cache after a late reply. The client receives
    $a_1$ at 133\,ms, so the key stays up for the first two slots. At
    200\,ms the server replays the step with the reported key states.}
  \label{fig:inference_history}
\end{figure}
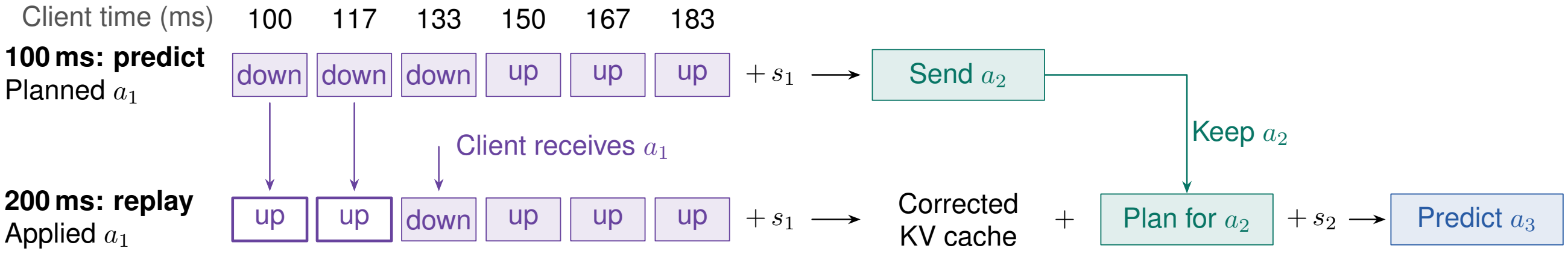

\paragraph{Correcting the action history.}
The server predicts the next action before the client finishes applying
the current one. It initially assumes the client will apply the last
predicted action as scheduled. However, the client may skip subactions
if a reply arrives late or combine several subactions if a frame is dropped.
At the next inference step, the server reruns the previous step using
the subactions the client actually applied. This corrects the model's KV
cache without changing the prediction already sent to the client
(\cref{fig:inference_history}).

\subsection{Real-Time Stress Tests}
\label{sec:appendix_stress}

\paragraph{Match setup.}
For the matches in \cref{sec:stress}, we use machines with two RTX PRO
4500 GPUs, one per player. Both players use fixed loadouts. Neither bot
can open the in-game menu, so neither can leave a match early. The UI
displays level 41 for both players and hides the player list, emote menu,
and chat. The client rebuilds its object capture on each frame up to the
object limit.

\paragraph{Latency measurements.}
We measure end-to-end latency on the client's clock from the start of the
frame that captures the state to the start of the frame that picks up the
prediction. The client checks for replies once per frame. Without added
stress, latency is $50.5 \pm 3.8$\,ms with our protocol (mean $\pm$ s.d.\
over 430{,}350 inferences from both players across all baseline matches).
For 95.9\% of these inferences, pickup takes three frames at 60\,FPS.
With play on arrival, latency is $44.4 \pm 10.7$\,ms (mean $\pm$ s.d.).

With our protocol, the action is ready on the server $38.4 \pm 0.9$\,ms
after capture. On average, capturing and sending the state takes
3.3\,ms, queueing 1.4\,ms, constructing the inputs 3.8\,ms, running
the model 29.6\,ms, and sending the reply 0.2\,ms.

\paragraph{Fixed and variable delay.}
To target end-to-end latencies of 100 and 150\,ms (6 and 9 frames at
60\,FPS), we delay server replies by 50 and 100\,ms with our protocol
and by 56 and 106\,ms with play on arrival, respectively. For variable
delay, we sample the added delay uniformly from 10 to 90\,ms for each
reply and preserve reply order.

\paragraph{Update loss and frame rate.}
When we drop an update, the client still applies the inputs, but the
server receives neither the game state nor the inputs for that frame.
In the 40\,FPS test, end-to-end latency is 50\,ms for at least 95\% of
predictions on each client.

\section{Human Evaluation Details}
\label{sec:appendix_human_eval}

In the human evaluation, annotators watch 10-second clips and try to
distinguish the play of a model from that of a human player. We design every
step so that annotators can rely only on behavior and not on incidental cues
such as the avatar, account, map, video quality, interface, or player names.
We evaluate the 1.2B model trained on 16k to 1M hours and the four baselines
in all 4 games. \Cref{tab:human_eval_games} summarizes the settings for each
game.

\paragraph{Model footage.}
We record every model under the same conditions. Each model plays on public
servers of the live games from which the human recordings originate,
alongside real players, with two clients per run and several runs in
parallel. Every model plays until it has accumulated at
least 120 minutes of active play per game, as measured by the detectors
described below rather than by wall-clock time. 
We match the client settings to those of human players: Shift Lock
is enabled in every game, and we use the control mode chosen by most human
players of each game. In Rivals, the interface shows the same player level
(250) for every player, so that differences between test accounts cannot
affect the models differently. 

\paragraph{Human footage.}
We select human footage from recordings of real players in the same games,
drawn from our daily collection of recordings. We consider recordings of 5 to
60 minutes in a random order with a fixed seed and accept them in that order,
so that the selection is deterministic. A recording must pass three checks in
turn. It contains only keyboard and mouse input, matching the input of the
models. Its viewport has an aspect ratio of 16:9, matching the
1920$\times$1080 view of the models. It contains active play according to
the same detector that we apply to the model footage. To increase diversity,
we include at most 15 minutes per player and 120 minutes per game and
truncate the window that crosses either limit. We further match the
environment in which the models played. In TSB, we use only recordings of the
plain map from November 27 to 30, 2026, as an autumn-themed map was in place
until November 26. In Volleyball, we use only recordings on the holiday court
on which the models played. We identify the court by the extent of its map
geometry, approximately $767 \times 229 \times 323$ studs for the holiday
hall and $1{,}620 \times 300 \times 1{,}620$ studs for the beach court, and
we checked a sample of model sessions in the same way. In Rivals, we use only
the Arena map for both models and humans. As the models play on new test
accounts, we include only human players who use the starter loadout of a new
account (assault rifle, handgun, fists, and grenade).

\paragraph{Active play.}
We take clips only from active play and exclude menus, lobbies, loading
screens, and spectating. The same game-specific detectors define active play
for models and humans (\cref{tab:human_eval_games}).

\paragraph{Rendering.}
We re-render both model and human recordings at 1920$\times$1080 with
the same production video renderer, engine version, graphics settings,
and frame step of 17\,ms. In its evaluation mode, the renderer hides the objects that
identify a player, does not restore clothing, and anonymizes usernames that
it detects by optical character recognition. Before rendering, we strip the
avatar of the recorded player, whether model or human, to a default body. We
remove clothing, accessories, hair, face, and skin color and give every body
part the same fixed color. 

\paragraph{Clips.}
All clips last exactly 10 seconds. For the models, we consider
non-overlapping 10-second slots that start 1 second into a period of active
play. We draw each model's clips from its matches or sessions in turn, in an
order fixed by a seed, so that every match contributes one clip before any
match contributes a second. This spreads the clips over as many matches as
possible. In Rivals, we prefer matches against real players. We select 360
clips per model and game and use 333. For humans, we take consecutive 10-second slots
from each window of active play, separated by gaps of 0.5 seconds. We remove
nearly empty clips, whose bit rate is below 10\% of the median bit rate of
the game's model clips, such as a black world behind the interface. We keep
calm but valid clips, as stillness is part of behavior. We encode every clip
in the same way, as 1920$\times$1080 H.264 video without audio or metadata.
We cap the bit rate at the lowest source bit rate among the model renders and
human windows of the game, so that neither side appears sharper or more
compressed (\cref{tab:human_eval_games}). Opaque boxes at fixed positions in
both clips cover interface elements that could reveal a new or test account,
a leaderboard, or the client language, for example the beginner tasks and
scoreboard avatars in Rivals and the player list in TSB. In games with floating name tags or
in-world leaderboards, such as TSB and Volleyball, we pixelate all on-screen
text up to 80 pixels tall in both clips.

\paragraph{Packages.}
We build one package per model and game for a web-based annotation tool.
Each package contains 500 questions: 333 pairs of a model clip and a human
clip and 167 pairs of two human clips. The latter serve as a control for
chance level and annotator bias. All packages of a game use the same human
clips, so that every model is compared with the same human reference. Within
a package, no human clip appears twice, and the two clips of a human--human
pair come from different recordings. We place the human clip of each model--human
pair on the left or right at random, shuffle the pairs, and give the files
neutral names. We store the answer keys outside the packages. We verify
automatically that every package contains 500 pairs split 333/167, 1{,}000
videos at 1920$\times$1080 lasting 10.00 to 10.01 seconds, and 333 distinct
model clips.

\begin{figure*}[t]
\centering
\includegraphics[width=\linewidth]{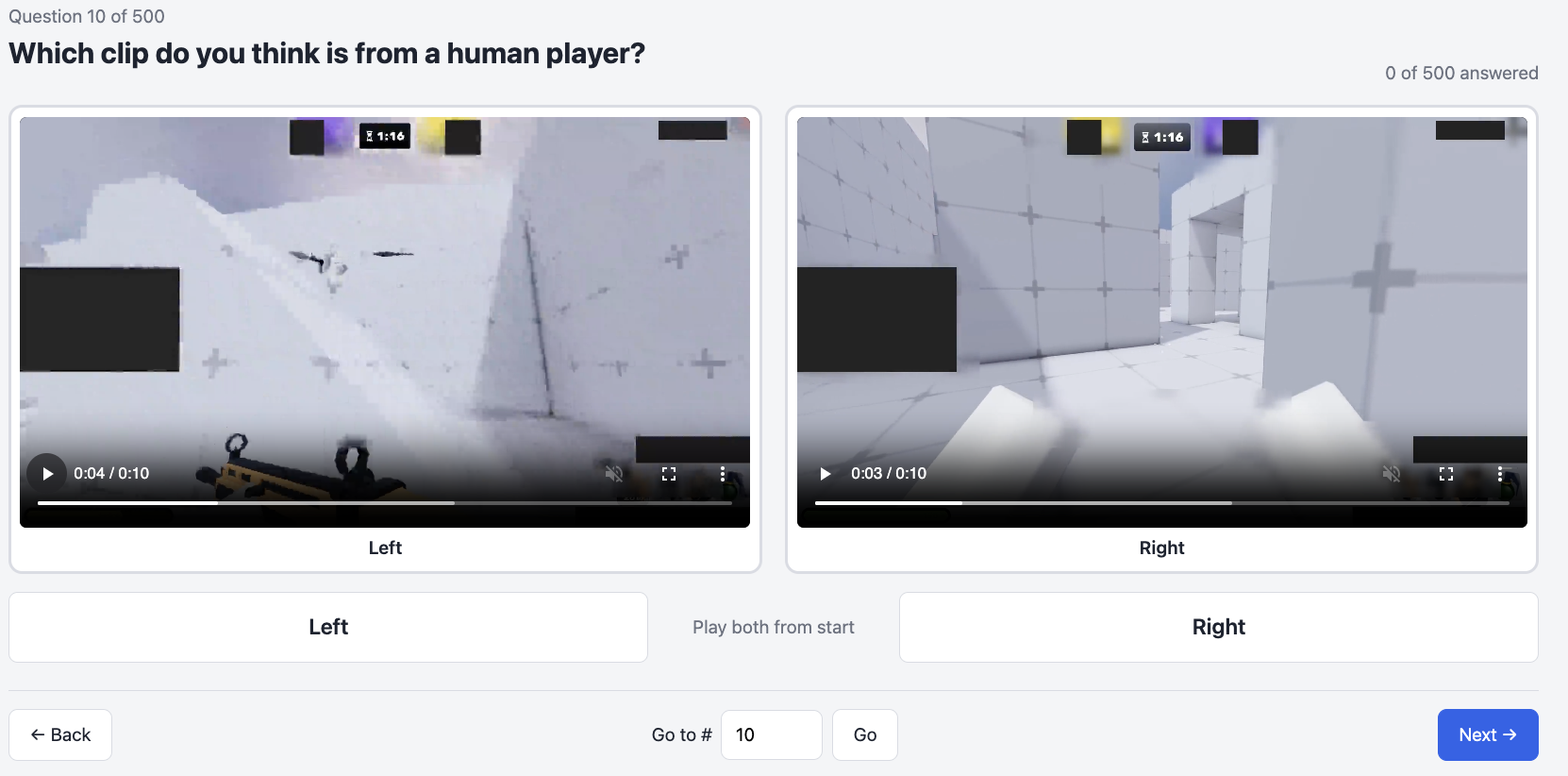}
\caption{The web-based annotation tool, showing one question of a Rivals
  package. The two 10-second clips play side by side in a loop, and the
  annotator selects the clip they believe shows a human player. One clip
  shows a model and the other a human player, or, in a control question,
  both show human players. Black boxes mask interface elements that could
  reveal a test account.}
\label{fig:webtool}
\end{figure*}

\paragraph{Annotation.}
The tool shows the two clips of a question side by side in a loop
(\cref{fig:webtool}), and annotators can pause, scrub, and restart both
clips together. We tell
annotators that each question shows one human player and one bot and ask
``Which clip do you think is from a human player?'' Annotators select the
left or right clip, can change their answers until they finish, and must
answer every question. Our annotators are external, experienced game
players. Of the 44 packages, 39 were evaluated by three annotators each
and five by two. We report the percentage of model--human pairs in which annotators
select the model clip, pooled across games and annotators.

The human--human pairs help ensure the quality of the evaluation. Both clips
of such a pair show human players, so no answer is correct, and annotators
should choose either side equally often. As annotators cannot tell these
pairs from model--human pairs, a departure from this rate reveals a bias that
is unrelated to the models, such as a preference for one side of the screen.
The control pairs thus provide the chance level against which we compare the
models.

\paragraph{Limitations.}
The models play on new test accounts. We mask visible account cues and
restrict Rivals players to the starter loadout, but subtler cues of a new
account may remain.
Matching maps and events, such as the Volleyball holiday court and
the TSB plain map, limits the time window and thus the number of human
recordings. The bit-rate cap differs between games and, in Volleyball and
TSB, slightly between packages, although the model and human clips of a
package always share the same cap. The other players on a server vary
between sessions. The clips of some models come from fewer distinct
sessions. For example, the TSB clips of the re-recorded 62k-hour model come
from 6 long sessions, whereas its Tower of Hell clips come from 47 matches.

\begin{table*}[t]
\centering
\footnotesize
\caption{Settings of the human evaluation for each game. Human recordings
  gives the number of recordings of real players from which the human clips
  are drawn. Model and human clips of the same package share the bit-rate
  cap.}
\label{tab:human_eval_games}
\begin{tabular}{l p{4.6cm} p{5.6cm} r}
\toprule
\textbf{Game} & \textbf{Active play} & \textbf{Human recordings} & \textbf{Bit-rate cap} \\
\midrule
Rivals & live duel play within matches & about 100, Arena map, starter loadout & 0.66\,Mb/s \\
TSB & all play while the player is alive and no menu is open & 18 from 17 players, plain map, November 27--30 & 3.10\,Mb/s \\
Volleyball & rallies, from the start position to the point & 32, holiday court & 2.63\,Mb/s \\
Tower of Hell & tower rounds, including partial rounds & 15 & 0.70\,Mb/s \\
\bottomrule
\end{tabular}
\end{table*}

\section{Per-Game Results}
\label{sec:appendix_per_game}

\begin{figure*}[t]
\centering
\includegraphics[width=\linewidth]{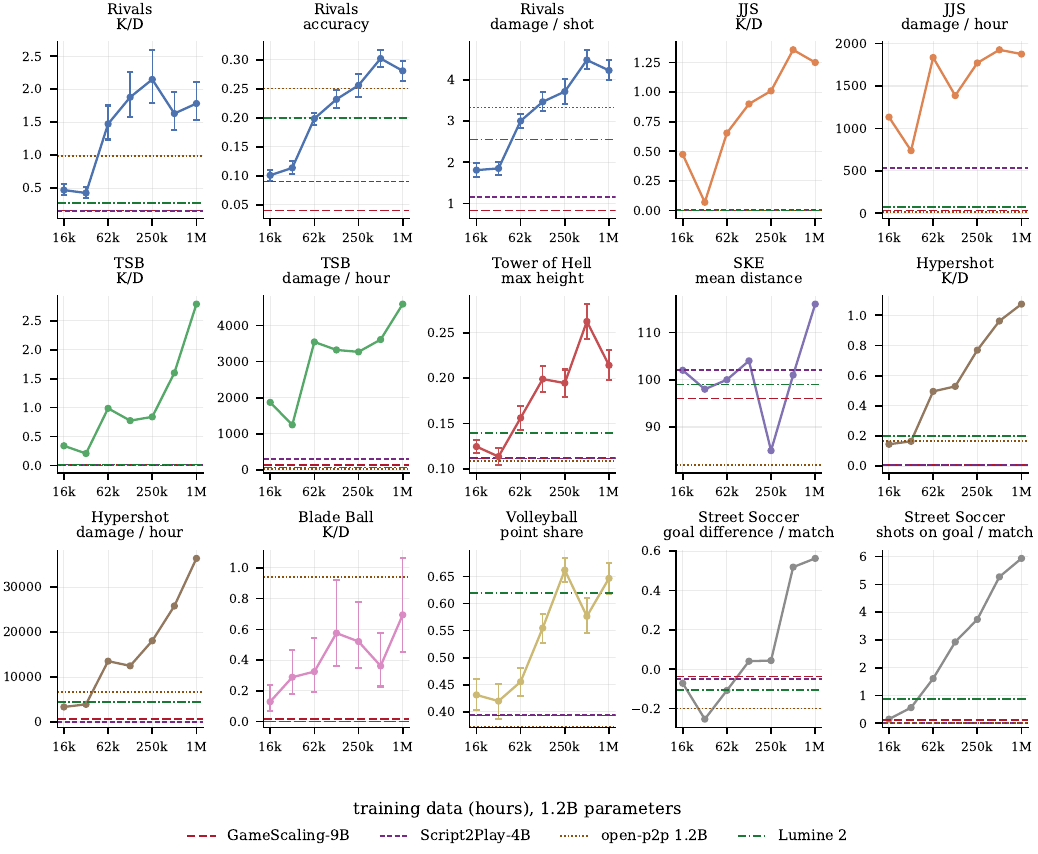}
\caption{Individual competency metrics for each of the nine games as a function of training set size for the 1.2B model (16k to 1M hours). Error bars indicate 90\% intervals where available. Dashed lines denote the baselines.
  }
\label{fig:data_scaling_per_game}
\end{figure*}

\begin{figure*}[t]
\centering
\includegraphics[width=\linewidth]{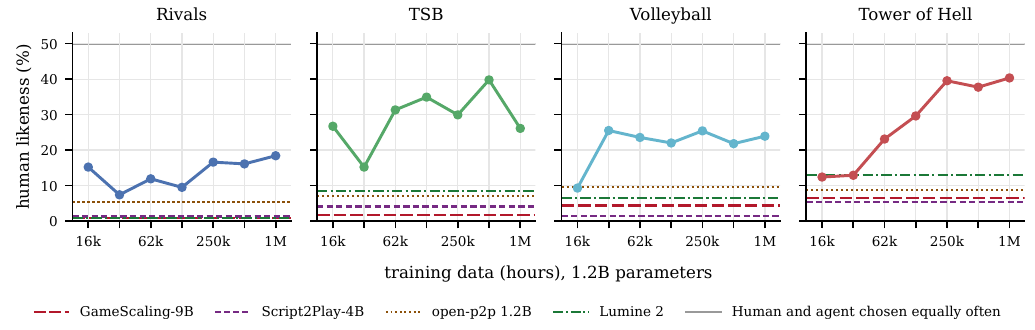}
\caption{Human likeness for each game as a function of training set size for the 1.2B model (16k to 1M hours). We report the percentage of model-versus-human questions in which annotators select the model as the human. Dashed lines denote the baselines. At 50\%, annotators choose the human and the agent equally often.}
\label{fig:human_likeness_per_game}
\end{figure*}
\begin{table*}[t]
\centering
\footnotesize
\setlength{\tabcolsep}{3.5pt}
\caption{Competency scores. We standardize each metric using the mean and
  sample standard deviation of the seven 1.2B RoPlay checkpoints. We use
  the same statistics for the four baselines. We average the standardized
  metrics within each game, then average the nine game scores with equal
  weight. The fitted slope is $+1.26$ score units per tenfold increase in
  training data ($R^2 = 0.95$). Excluding SKE gives $+1.37$ ($R^2 = 0.96$).}
\label{tab:competency}
\resizebox{\ifdim\width>\linewidth\linewidth\else\width\fi}{!}{%
\begin{tabular}{l r r r r r r r r r r r}
\toprule
\textbf{Model} & \textbf{Rivals} & \textbf{JJS} & \textbf{TSB} & \textbf{Tower of Hell} & \textbf{SKE} & \textbf{Hypershot} & \textbf{Blade Ball} & \textbf{Volleyball} & \textbf{Street Soccer} & \textbf{Competency} & \textbf{w/o SKE} \\
\midrule
1.2B, 16k h & $-1.36$ & $-0.81$ & $-0.95$ & $-1.07$ & $+0.13$ & $-1.16$ & $-1.47$ & $-1.03$ & $-0.89$ & $\mathbf{-0.96}$ & $-1.09$ \\
1.2B, 31k h & $-1.32$ & $-1.69$ & $-1.30$ & $-1.28$ & $-0.31$ & $-1.11$ & $-0.65$ & $-1.14$ & $-1.09$ & $\mathbf{-1.10}$ & $-1.20$ \\
1.2B, 62k h & $-0.09$ & $+0.16$ & $+0.16$ & $-0.47$ & $-0.09$ & $-0.25$ & $-0.46$ & $-0.79$ & $-0.62$ & $\mathbf{-0.27}$ & $-0.29$ \\
1.2B, 125k h & $+0.39$ & $-0.06$ & $-0.06$ & $+0.35$ & $+0.34$ & $-0.24$ & $+0.84$ & $+0.19$ & $-0.09$ & $\mathbf{+0.19}$ & $+0.17$ \\
1.2B, 250k h & $+0.70$ & $+0.49$ & $-0.04$ & $+0.26$ & $-1.74$ & $+0.32$ & $+0.56$ & $+1.26$ & $+0.09$ & $\mathbf{+0.21}$ & $+0.45$ \\
1.2B, 500k h & $+0.89$ & $+1.04$ & $+0.54$ & $+1.56$ & $+0.02$ & $+0.91$ & $-0.27$ & $+0.41$ & $+1.19$ & $\mathbf{+0.70}$ & $+0.78$ \\
1.2B, 1M h & $+0.79$ & $+0.87$ & $+1.65$ & $+0.64$ & $+1.66$ & $+1.51$ & $+1.45$ & $+1.11$ & $+1.41$ & $\mathbf{+1.23}$ & $+1.18$ \\
\midrule
GameScaling-9B & $-2.08$ & $-2.55$ & $-1.90$ & $-1.31$ & $-0.53$ & $-1.46$ & $-2.06$ & $-1.41$ & $-0.84$ & $\mathbf{-1.57}$ & $-1.70$ \\
Script2Play-4B & $-1.77$ & $-1.99$ & $-1.82$ & $-1.32$ & $+0.13$ & $-1.48$ & $-2.14$ & $-1.40$ & $-0.88$ & $\mathbf{-1.41}$ & $-1.60$ \\
open-p2p 1.2B & $-0.01$ & $-2.57$ & $-1.95$ & $-1.36$ & $-2.06$ & $-0.98$ & $+2.72$ & $-1.61$ & $-1.13$ & $\mathbf{-0.99}$ & $-0.86$ \\
Lumine 2 & $-0.81$ & $-2.50$ & $-1.93$ & $-0.78$ & $-0.20$ & $-1.03$ & $-2.14$ & $+0.84$ & $-0.78$ & $\mathbf{-1.04}$ & $-1.14$ \\
\bottomrule
\end{tabular}%
}
\end{table*}

\begin{table}[t]
\centering
\footnotesize
\setlength{\tabcolsep}{3.5pt}
\caption{Scaling with training data at fixed model size. For each game
  and for overall competency, we regress the score on $\log_{10} D$ by
  ordinary least squares. Here $D$ is the number of training hours for
  each of the seven 1.2B RoPlay checkpoints (16k to 1M hours).}
\label{tab:data_fits}
\resizebox{\ifdim\width>\linewidth\linewidth\else\width\fi}{!}{%
\begin{tabular}{l r r}
\toprule
\textbf{Game} & \textbf{Slope (score units per $10\times$)} & $R^2$ \\
\midrule
Rivals & $+1.38$ & 0.86 \\
JJS & $+1.28$ & 0.74 \\
TSB & $+1.33$ & 0.80 \\
Tower of Hell & $+1.36$ & 0.79 \\
SKE & $+0.43$ & 0.08 \\
Hypershot & $+1.50$ & 0.96 \\
Blade Ball & $+1.25$ & 0.66 \\
Volleyball & $+1.37$ & 0.80 \\
Street Soccer & $+1.44$ & 0.91 \\
\midrule
Competency & $+1.26$ & 0.95 \\
\bottomrule
\end{tabular}%
}
\end{table}

\begin{table}[t]
\centering
\footnotesize
\setlength{\tabcolsep}{3.5pt}
\caption{Rivals: 1v1 round robin, with metrics pooled across matches.
  $^\dagger$~denotes metrics included in the competency score. Brackets
  indicate 90\% intervals. $n$ denotes the number of matches.}
\label{tab:rivals}
\resizebox{\ifdim\width>\linewidth\linewidth\else\width\fi}{!}{%
\begin{tabular}{l r r r r}
\toprule
\textbf{Model} & $n$ & \textbf{K/D}$^\dagger$ & \textbf{accuracy}$^\dagger$ & \textbf{damage / shot}$^\dagger$ \\
\midrule
1.2B, 16k h & 137 & 0.469 {\tiny[0.388, 0.562]} & 0.101 {\tiny[0.091, 0.111]} & 1.81 {\tiny[1.65, 1.98]} \\
1.2B, 31k h & 137 & 0.425 {\tiny[0.347, 0.515]} & 0.114 {\tiny[0.104, 0.125]} & 1.85 {\tiny[1.68, 2.02]} \\
1.2B, 62k h & 130 & 1.47 {\tiny[1.24, 1.75]} & 0.199 {\tiny[0.188, 0.209]} & 3.00 {\tiny[2.84, 3.17]} \\
1.2B, 125k h & 130 & 1.88 {\tiny[1.58, 2.26]} & 0.232 {\tiny[0.217, 0.247]} & 3.47 {\tiny[3.24, 3.70]} \\
1.2B, 250k h & 130 & 2.15 {\tiny[1.79, 2.60]} & 0.256 {\tiny[0.236, 0.276]} & 3.72 {\tiny[3.41, 4.02]} \\
1.2B, 500k h & 129 & 1.63 {\tiny[1.38, 1.96]} & 0.303 {\tiny[0.289, 0.318]} & 4.48 {\tiny[4.26, 4.73]} \\
1.2B, 1M h & 129 & 1.78 {\tiny[1.53, 2.11]} & 0.281 {\tiny[0.264, 0.299]} & 4.23 {\tiny[3.99, 4.49]} \\
\midrule
GameScaling-9B & 109 & 0.158 {\tiny[0.109, 0.222]} & 0.040 {\tiny[0.035, 0.046]} & 0.830 {\tiny[0.737, 0.931]} \\
Script2Play-4B & 106 & 0.155 {\tiny[0.113, 0.201]} & 0.090 {\tiny[0.079, 0.102]} & 1.16 {\tiny[1.01, 1.32]} \\
open-p2p 1.2B & 105 & 0.984 {\tiny[0.801, 1.21]} & 0.251 {\tiny[0.240, 0.263]} & 3.33 {\tiny[3.19, 3.48]} \\
Lumine 2 & 106 & 0.272 {\tiny[0.212, 0.341]} & 0.200 {\tiny[0.168, 0.234]} & 2.56 {\tiny[2.17, 2.99]} \\
\bottomrule
\end{tabular}%
}
\end{table}

\begin{table}[t]
\centering
\footnotesize
\setlength{\tabcolsep}{3.5pt}
\caption{Jujutsu Shenanigans (JJS): 30-minute free-for-all sessions.
  $^\dagger$~denotes metrics included in the competency score.
  $n$ denotes the number of bot-sessions.}
\label{tab:jjs}
\resizebox{\ifdim\width>\linewidth\linewidth\else\width\fi}{!}{%
\begin{tabular}{l r r r}
\toprule
\textbf{Model} & $n$ & \textbf{K/D}$^\dagger$ & \textbf{damage / hour}$^\dagger$ \\
\midrule
1.2B, 16k h & 56 & 0.474 & 1{,}134 \\
1.2B, 31k h & 56 & 0.070 & 738 \\
1.2B, 62k h & 56 & 0.654 & 1{,}836 \\
1.2B, 125k h & 56 & 0.900 & 1{,}387 \\
1.2B, 250k h & 55 & 1.01 & 1{,}771 \\
1.2B, 500k h & 55 & 1.36 & 1{,}926 \\
1.2B, 1M h & 56 & 1.25 & 1{,}876 \\
\midrule
GameScaling-9B & 78 & 0.000 & 32.6 \\
Script2Play-4B & 78 & 0.006 & 532 \\
open-p2p 1.2B & 78 & 0.000 & 16.5 \\
Lumine 2 & 78 & 0.000 & 74.1 \\
\bottomrule
\end{tabular}%
}
\end{table}

\begin{table}[t]
\centering
\footnotesize
\setlength{\tabcolsep}{3.5pt}
\caption{The Strongest Battlegrounds (TSB): 30-minute free-for-all sessions.
  $^\dagger$~denotes metrics included in the competency score.
  $n$ denotes the number of bot-sessions.}
\label{tab:tsb}
\resizebox{\ifdim\width>\linewidth\linewidth\else\width\fi}{!}{%
\begin{tabular}{l r r r}
\toprule
\textbf{Model} & $n$ & \textbf{K/D}$^\dagger$ & \textbf{damage / hour}$^\dagger$ \\
\midrule
1.2B, 16k h & 52 & 0.341 & 1{,}871 \\
1.2B, 31k h & 52 & 0.207 & 1{,}248 \\
1.2B, 62k h & 52 & 0.988 & 3{,}542 \\
1.2B, 125k h & 68 & 0.776 & 3{,}321 \\
1.2B, 250k h & 52 & 0.841 & 3{,}267 \\
1.2B, 500k h & 52 & 1.60 & 3{,}607 \\
1.2B, 1M h & 52 & 2.79 & 4{,}589 \\
\midrule
GameScaling-9B & 68 & 0.011 & 143 \\
Script2Play-4B & 68 & 0.016 & 308 \\
open-p2p 1.2B & 68 & 0.000 & 27.5 \\
Lumine 2 & 68 & 0.015 & 69.5 \\
\bottomrule
\end{tabular}%
}
\end{table}

\begin{table}[t]
\centering
\footnotesize
\setlength{\tabcolsep}{3.5pt}
\caption{Tower of Hell: 40-minute sessions with the same towers for all
  bots. $^\dagger$~denotes the metric included in the competency score.
  Brackets indicate 90\% intervals. $n$ denotes the number of bot-sessions.}
\label{tab:tower_of_hell}
\resizebox{\ifdim\width>\linewidth\linewidth\else\width\fi}{!}{%
\begin{tabular}{l r r r r r}
\toprule
\textbf{Model} & $n$ & \textbf{max height}$^\dagger$ & \textbf{finish rate} & \textbf{deaths / round} & \textbf{falls / round} \\
\midrule
1.2B, 16k h & 37 & 0.124 {\tiny[0.117, 0.131]} & 0.000 & 0.000 & 0.873 \\
1.2B, 31k h & 37 & 0.113 {\tiny[0.104, 0.123]} & 0.000 & 0.019 & 0.755 \\
1.2B, 62k h & 36 & 0.156 {\tiny[0.143, 0.170]} & 0.000 & 0.952 & 10.9 \\
1.2B, 125k h & 36 & 0.199 {\tiny[0.185, 0.213]} & 0.000 & 2.91 & 17.4 \\
1.2B, 250k h & 37 & 0.195 {\tiny[0.180, 0.210]} & 0.000 & 1.31 & 10.0 \\
1.2B, 500k h & 37 & 0.263 {\tiny[0.244, 0.282]} & 0.000 & 1.86 & 10.7 \\
1.2B, 1M h & 37 & 0.214 {\tiny[0.198, 0.231]} & 0.000 & 1.26 & 7.47 \\
\midrule
GameScaling-9B & 43 & 0.112 {\tiny[0.104, 0.120]} & 0.000 & 0.000 & 0.359 \\
Script2Play-4B & 43 & 0.111 {\tiny[0.105, 0.117]} & 0.000 & 0.019 & 0.585 \\
open-p2p 1.2B & 43 & 0.109 {\tiny[0.105, 0.112]} & 0.000 & 0.000 & 0.059 \\
Lumine 2 & 43 & 0.140 {\tiny[0.135, 0.144]} & 0.000 & 0.018 & 2.43 \\
\bottomrule
\end{tabular}%
}
\end{table}

\begin{table}[t]
\centering
\footnotesize
\setlength{\tabcolsep}{3.5pt}
\caption{Speed Keyboard Escape (SKE): solo play in five-minute periods.
  We target 12 periods per model. $n$ denotes the number of periods
  included in the analysis. $^\dagger$~denotes the metric included in
  the competency score.}
\label{tab:ske}
\resizebox{\ifdim\width>\linewidth\linewidth\else\width\fi}{!}{%
\begin{tabular}{l r r r r}
\toprule
\textbf{Model} & $n$ & \textbf{mean distance}$^\dagger$ & \textbf{mean stage reached} & \textbf{best stage reached} \\
\midrule
1.2B, 16k h & 14 & 102 & 0.900 & 1.00 \\
1.2B, 31k h & 16 & 98.0 & 0.900 & 1.00 \\
1.2B, 62k h & 13 & 100 & 0.900 & 1.00 \\
1.2B, 125k h & 17 & 104 & 0.900 & 1.00 \\
1.2B, 250k h & 16 & 85.0 & 0.700 & 1.00 \\
1.2B, 500k h & 12 & 101 & 0.800 & 1.00 \\
1.2B, 1M h & 12 & 116 & 0.900 & 1.00 \\
\midrule
GameScaling-9B & 13 & 96.0 & 0.900 & 1.00 \\
Script2Play-4B & 7 & 102 & 1.00 & 1.00 \\
open-p2p 1.2B & 12 & 82.0 & 0.800 & 1.00 \\
Lumine 2 & 12 & 99.0 & 0.900 & 1.00 \\
\bottomrule
\end{tabular}%
}
\end{table}

\begin{table}[t]
\centering
\footnotesize
\setlength{\tabcolsep}{3.5pt}
\caption{Hypershot: 12v12 team deathmatch alongside the game's AI,
  in 40-minute sessions. $^\dagger$~denotes metrics included in the
  competency score. $n$ denotes the number of bot-sessions.}
\label{tab:hypershot}
\resizebox{\ifdim\width>\linewidth\linewidth\else\width\fi}{!}{%
\begin{tabular}{l r r r r}
\toprule
\textbf{Model} & $n$ & \textbf{K/D}$^\dagger$ & \textbf{damage / hour}$^\dagger$ & \textbf{kills / hour} \\
\midrule
1.2B, 16k h & 32 & 0.146 & 3{,}353 & 4.70 \\
1.2B, 31k h & 42 & 0.165 & 3{,}931 & 5.14 \\
1.2B, 62k h & 42 & 0.496 & 13{,}544 & 19.2 \\
1.2B, 125k h & 42 & 0.529 & 12{,}498 & 21.0 \\
1.2B, 250k h & 42 & 0.769 & 18{,}073 & 30.4 \\
1.2B, 500k h & 32 & 0.962 & 25{,}822 & 43.5 \\
1.2B, 1M h & 42 & 1.07 & 36{,}412 & 59.3 \\
\midrule
GameScaling-9B & 48 & 0.009 & 642 & 0.359 \\
Script2Play-4B & 48 & 0.010 & 46.8 & 0.101 \\
open-p2p 1.2B & 48 & 0.168 & 6{,}731 & 6.69 \\
Lumine 2 & 48 & 0.199 & 4{,}518 & 6.24 \\
\bottomrule
\end{tabular}%
}
\end{table}

\begin{table}[t]
\centering
\footnotesize
\setlength{\tabcolsep}{3.5pt}
\caption{Blade Ball: 1v1 round robin with 5--12 decided rounds per pair.
  We compute K/D as eliminations ($E$) divided by deaths ($D$). We
  transform the endpoints of the Wilson interval for $E/(E+D)$ to odds
  to obtain the interval for K/D. Parry success is the fraction of
  attempts that succeed; a dash denotes no attempts. $^\dagger$~denotes
  the metric included in the competency score. Brackets indicate 90\%
  intervals. $n$ denotes the number of decided rounds.}
\label{tab:blade_ball}
\resizebox{\ifdim\width>\linewidth\linewidth\else\width\fi}{!}{%
\begin{tabular}{l r r r r r r}
\toprule
\textbf{Model} & $n$ & \textbf{K/D}$^\dagger$ & \textbf{round win share} & \textbf{first-targeting survival} & \textbf{survival when targeted} & \textbf{parry success} \\
\midrule
1.2B, 16k h & 105 & 0.129 {\tiny[0.070, 0.237]} & 0.410 {\tiny[0.334, 0.490]} & 0.338 {\tiny[0.255, 0.433]} & 0.333 {\tiny[0.259, 0.417]} & 0.138 {\tiny[0.102, 0.183]} \\
1.2B, 31k h & 102 & 0.288 {\tiny[0.179, 0.465]} & 0.490 {\tiny[0.410, 0.571]} & 0.467 {\tiny[0.375, 0.561]} & 0.594 {\tiny[0.521, 0.663]} & 0.292 {\tiny[0.241, 0.348]} \\
1.2B, 62k h & 95 & 0.325 {\tiny[0.193, 0.546]} & 0.579 {\tiny[0.495, 0.659]} & 0.475 {\tiny[0.374, 0.579]} & 0.636 {\tiny[0.558, 0.708]} & 0.369 {\tiny[0.309, 0.435]} \\
1.2B, 125k h & 90 & 0.576 {\tiny[0.360, 0.921]} & 0.633 {\tiny[0.547, 0.712]} & 0.603 {\tiny[0.495, 0.702]} & 0.686 {\tiny[0.607, 0.755]} & 0.507 {\tiny[0.438, 0.576]} \\
1.2B, 250k h & 102 & 0.521 {\tiny[0.348, 0.779]} & 0.529 {\tiny[0.448, 0.609]} & 0.443 {\tiny[0.355, 0.535]} & 0.644 {\tiny[0.573, 0.709]} & 0.332 {\tiny[0.279, 0.389]} \\
1.2B, 500k h & 101 & 0.362 {\tiny[0.228, 0.574]} & 0.535 {\tiny[0.453, 0.614]} & 0.452 {\tiny[0.360, 0.548]} & 0.595 {\tiny[0.519, 0.667]} & 0.362 {\tiny[0.305, 0.423]} \\
1.2B, 1M h & 98 & 0.694 {\tiny[0.454, 1.06]} & 0.633 {\tiny[0.550, 0.708]} & 0.562 {\tiny[0.460, 0.660]} & 0.684 {\tiny[0.609, 0.751]} & 0.422 {\tiny[0.363, 0.482]} \\
\midrule
GameScaling-9B & 105 & 0.016 {\tiny[0.003, 0.071]} & 0.390 {\tiny[0.316, 0.471]} & 0.015 {\tiny[0.003, 0.066]} & 0.015 {\tiny[0.003, 0.066]} & 1.00 {\tiny[0.270, 1.00]} \\
Script2Play-4B & 94 & 0.000 {\tiny[0.000, 0.042]} & 0.319 {\tiny[0.246, 0.402]} & 0.000 {\tiny[0.000, 0.041]} & 0.000 {\tiny[0.000, 0.041]} & 0.000 {\tiny[0.000, 0.730]} \\
open-p2p 1.2B & 100 & 0.939 {\tiny[0.624, 1.41]} & 0.670 {\tiny[0.589, 0.742]} & 0.691 {\tiny[0.593, 0.775]} & 0.766 {\tiny[0.703, 0.819]} & 0.915 {\tiny[0.863, 0.949]} \\
Lumine 2 & 90 & 0.000 {\tiny[0.000, 0.044]} & 0.311 {\tiny[0.237, 0.396]} & 0.000 {\tiny[0.000, 0.042]} & 0.000 {\tiny[0.000, 0.042]} & -- \\
\bottomrule
\end{tabular}%
}
\end{table}

\begin{table}[t]
\centering
\footnotesize
\setlength{\tabcolsep}{3.5pt}
\caption{Volleyball: 282 validated 3v3 matches, with three copies of one
  model per team. Each of the 55 model pairs played at least twice on
  each side. Point share is the total number of points won divided by
  the total number of points played across all $n$ matches. Match win
  share counts each match once per team, not once per agent.
  $^\dagger$~denotes the metric included in the competency score.
  Brackets indicate 90\% intervals.}
\label{tab:volleyball}
\resizebox{\ifdim\width>\linewidth\linewidth\else\width\fi}{!}{%
\begin{tabular}{l r r r}
\toprule
\textbf{Model} & $n$ & \textbf{point share}$^\dagger$ & \textbf{match win share} \\
\midrule
1.2B, 16k h & 52 & 0.431 {\tiny[0.404, 0.460]} & 0.346 {\tiny[0.248, 0.460]} \\
1.2B, 31k h & 49 & 0.420 {\tiny[0.387, 0.451]} & 0.327 {\tiny[0.228, 0.443]} \\
1.2B, 62k h & 53 & 0.456 {\tiny[0.430, 0.481]} & 0.396 {\tiny[0.293, 0.509]} \\
1.2B, 125k h & 52 & 0.555 {\tiny[0.527, 0.581]} & 0.731 {\tiny[0.620, 0.819]} \\
1.2B, 250k h & 53 & 0.662 {\tiny[0.639, 0.683]} & 0.943 {\tiny[0.867, 0.977]} \\
1.2B, 500k h & 51 & 0.576 {\tiny[0.546, 0.609]} & 0.686 {\tiny[0.572, 0.781]} \\
1.2B, 1M h & 53 & 0.646 {\tiny[0.618, 0.675]} & 0.868 {\tiny[0.773, 0.927]} \\
\midrule
GameScaling-9B & 45 & 0.393 {\tiny[0.361, 0.422]} & 0.244 {\tiny[0.156, 0.362]} \\
Script2Play-4B & 46 & 0.394 {\tiny[0.366, 0.420]} & 0.043 {\tiny[0.014, 0.123]} \\
open-p2p 1.2B & 56 & 0.373 {\tiny[0.345, 0.397]} & 0.089 {\tiny[0.044, 0.172]} \\
Lumine 2 & 54 & 0.620 {\tiny[0.573, 0.665]} & 0.741 {\tiny[0.633, 0.826]} \\
\bottomrule
\end{tabular}%
}
\end{table}

\begin{table}[t]
\centering
\footnotesize
\setlength{\tabcolsep}{3.5pt}
\caption{Street Soccer: round robin with one evaluated agent per team.
  The game's bots fill the remaining positions. We retained 1{,}331 of
  1{,}336 matches, requiring a recorded result and goal counts for both
  teams that agreed with the final score. For each model, all metrics
  use the same $n$ retained matches. $^\dagger$~denotes the metrics
  included in the competency score. Brackets indicate 90\% intervals
  for win share.}
\label{tab:street_soccer}
\resizebox{\ifdim\width>\linewidth\linewidth\else\width\fi}{!}{%
\begin{tabular}{l r r r r r r}
\toprule
\textbf{Model} & $n$ & \textbf{win share} & \textbf{goal difference / match}$^\dagger$ & \textbf{shots on goal / match}$^\dagger$ & \textbf{goals for / match} & \textbf{possession share} \\
\midrule
1.2B, 16k h & 254 & 0.114 {\tiny[0.085, 0.151]} & $-0.071$ & 0.150 & 0.224 & 0.383 \\
1.2B, 31k h & 158 & 0.051 {\tiny[0.029, 0.088]} & $-0.253$ & 0.563 & 0.139 & 0.559 \\
1.2B, 62k h & 307 & 0.173 {\tiny[0.140, 0.211]} & $-0.107$ & 1.61 & 0.274 & 0.564 \\
1.2B, 125k h & 293 & 0.273 {\tiny[0.232, 0.318]} & $0.041$ & 2.93 & 0.509 & 0.665 \\
1.2B, 250k h & 292 & 0.253 {\tiny[0.214, 0.297]} & $0.045$ & 3.74 & 0.664 & 0.698 \\
1.2B, 500k h & 158 & 0.468 {\tiny[0.404, 0.534]} & $0.519$ & 5.27 & 1.34 & 0.666 \\
1.2B, 1M h & 142 & 0.493 {\tiny[0.425, 0.561]} & $0.563$ & 5.94 & 1.37 & 0.673 \\
\midrule
GameScaling-9B & 274 & 0.073 {\tiny[0.051, 0.103]} & $-0.036$ & 0.117 & 0.084 & 0.476 \\
Script2Play-4B & 291 & 0.148 {\tiny[0.117, 0.185]} & $-0.048$ & 0.010 & 0.244 & 0.185 \\
open-p2p 1.2B & 215 & 0.093 {\tiny[0.065, 0.131]} & $-0.200$ & 0.005 & 0.158 & 0.225 \\
Lumine 2 & 278 & 0.094 {\tiny[0.069, 0.126]} & $-0.104$ & 0.881 & 0.147 & 0.551 \\
\bottomrule
\end{tabular}%
}
\end{table}

\section{Hyperparameters}
\label{sec:appendix_hyperparameters}

\Cref{tab:hparams} summarizes the architecture and optimization hyperparameters,
and \cref{tab:params} gives the number of parameters for each component.

\begin{table}[h]
  \caption{Architecture and optimization hyperparameters.}
  \label{tab:hparams}
  \begin{center}
    \begin{small}
      \begin{tabular}{llll}
        \toprule
        \multicolumn{2}{l}{Game-state tokenizer} & \multicolumn{2}{l}{Temporal transformer} \\
        \midrule
        Entity width & 256 & Context $M+1$ & 600 intervals (60\,s) \\
        Latents & $16 \times 256$ & Tokens per interval & 6 \\
        Perceiver blocks & 4 & Layers, width, heads & 24, 2048, 16 \\
        Heads & 8 (entities: 1 key--value head) & Feed-forward & Dense SwiGLU, hidden 5464 \\
        MLP hidden width & $\max(256, 64\lceil 2 d_{\mathrm{in}}/64\rceil)$ & Positions & RoPE, base $10^4$ \\
        Effect MLP hidden & 64 per type & Attention output dropout & 0.1 \\
        SwiGLU hidden & 768 (latents), 5632 (readout) & History MLP & $3072 \to 2048 \to 2048$ \\
        State tokens & $2 \times 2048$ & & \\
        Identity labels $L$ & 256 and \textsc{self} & & \\
        UI embeddings & 64 (image), 64 (text), 8 (font) & \multicolumn{2}{l}{Action decoder} \\
        \cmidrule{3-4}
        UI vocabulary threshold & 32 recordings & Layers, width, heads & 5, 256, 8 \\
        Part ID embeddings & 32 per field & Positions & 8 prefix + 12 slots \\
        Part vocabulary threshold & 32 recordings & Token fusion $\lambda$ & init 0.2, max 0.9 \\
        Effect texture embedding & 32 & & \\
        Length scale $\rho$ & 2048 (parts), 500 (effects) & & \\
        \midrule
        \multicolumn{2}{l}{Actions} & \multicolumn{2}{l}{Optimization} \\
        \midrule
        Subactions $K$ & 6 at 60\,Hz & Optimizer & AdamW, $\beta = (0.9, 0.999)$ \\
        Key slots & $5 \times 3072$ classes & Learning rate & $10^{-4}$, cosine to $10^{-5}$ \\
        Mouse-button slots & $2 \times 256$ classes & Weight decay & 0.1, linear weights only \\
        Relative movement & 31 and 29 bins & Gradient clipping & 1.0 \\
        Absolute cursor & $256 \times 256$ bins & Global batch & 128 sequences $\times$ 1200 intervals \\
        Scroll & 15 bins & z-loss $\lambda_z$ & $10^{-4}$ \\
        & & Precision & bf16 compute, fp32 parameters \\
        & & Augmentation & none \\
        & & Training budget & 1 epoch per subset \\
        & & Optimizer steps & 3{,}696 (16k) to 238{,}456 (1M) \\
        & & Hardware & 8--32 B200 GPUs \\
        \bottomrule
      \end{tabular}
    \end{small}
  \end{center}
\end{table}

\begin{table}[h]
  \caption{Parameter counts for the single architecture used throughout.
    The 1.2B designation refers to the temporal transformer. Counts are
    rounded independently and exclude only the run-dependent vocabulary
    tables, which add 64 parameters per UI image or text entry and 32 per
    mesh, texture, or material variant.}
  \label{tab:params}
  \begin{center}
    \begin{small}
      \begin{tabular}{lr}
        \toprule
        Component & Parameters \\
        \midrule
        Entity MLPs, null tokens, and fixed-size embeddings & 1.2M \\
        Context MLP and latent initialization & 1.1M \\
        Four Perceiver blocks & 9.1M \\
        Readout & 44.0M \\
        \emph{Game-state tokenizer subtotal} & \emph{55.5M} \\
        \midrule
        Temporal transformer & 1{,}208.7M \\
        Action decoder & 4.9M \\
        Action embeddings and heads & 2.0M \\
        History MLP & 10.5M \\
        \midrule
        Total excluding run-dependent tables & 1{,}281.6M \\
        \bottomrule
      \end{tabular}
    \end{small}
  \end{center}
\end{table}

\end{document}